%% file: main.tex
\documentclass[10pt,twocolumn,letterpaper]{article}

\usepackage[pagenumbers]{cvpr} 

\input{preamble}

\definecolor{cvprblue}{rgb}{0.21,0.49,0.74}
\usepackage[pagebackref,breaklinks,colorlinks,allcolors=cvprblue]{hyperref}

\def\confName{CVPR}
\def\confYear{2027}

\title{Clarify Before You Edit: Resolving Ambiguity in Intent-Aligned Image Editing}

\author{
Anya Ji$^{1}$\thanks{Work done during an internship at Adobe Research.}
\quad
Akshit Bhalla$^{2}$\thanks{Equal contribution.}
\quad
Fabian Caba Heilbron$^{2}$\footnotemark[2]\\
Alane Suhr$^{1}$\thanks{Equal supervision.}
\quad
Zhihong Ding$^{2}$\footnotemark[3]
\quad
Luis Figueroa$^{2}$\\
$^{1}$UC Berkeley \qquad $^{2}$Adobe Research
}

\begin{document}
\maketitle
\input{sec/0_abstract}    
\input{sec/01_intro}

\input{sec/02_related}

\input{sec/03_dataset}
\input{sec/04_method}
\input{sec/05_text_eval}
\input{sec/06_render_eval}
\input{sec/07_discussion}

{
    \small
    \bibliographystyle{ieeenat_fullname_unsrt}
    \bibliography{main}
}

\input{sec/X_suppl}

\end{document}

%% file: preamble.tex
\usepackage{booktabs}
\usepackage[table]{xcolor}
\usepackage{xspace}
\newcommand{\dataset}{\textsc{ClearEdit}\xspace}
\newcommand{\agent}{\textsc{ClarA}\xspace}
\usepackage{tabularx}

\usepackage{float}
\usepackage[most]{tcolorbox}
\makeatletter
\renewcommand{\paragraph}{\@startsection{paragraph}{4}{\z@}{1ex plus 0.2ex minus 0.2ex}{-1em}{\normalfont\normalsize\bfseries}}
\makeatother



%% file: sec/0_abstract.tex
\begin{abstract}
In instruction-guided image editing, users' requests are often underspecified, leaving editing models to make assumptions that may not align with users' intentions.
We train a proactive image editing agent that, when presented with underspecified edit requests, formulates clarification questions to elicit a user's hidden intents before an edit is executed, ultimately resulting in edits that better align with what the user has in mind.
We introduce the \dataset dataset, comprising 31,869 clarification questions across 9,846 image editing tasks. To construct the dataset, we compare edits from five image editing models given the same request and use their diverging editing choices to identify potentially unresolved decisions for clarification.
We use \dataset to train a clarification agent for image editing, \agent, through supervised fine-tuning and reinforcement learning with GRPO. \agent achieves an $F_1$ score of 0.74 in clarification question generation, compared to 0.43 on average across six state-of-the-art vision-language models (VLMs), with precision and recall measured against the dataset's clarification questions. \agent also learns when to ask a clarification question, asking on 96\% of ambiguous requests but only 14\% of fully specified ones.
Furthermore, incorporating \agent's clarifications improves downstream image editing, achieving 83\% of hidden user intents compared to 57\% from editing without clarifications.

\end{abstract}

%% file: sec/01_intro.tex
\section{Introduction}
To communicate efficiently, we design our linguistic contributions to avoid redundancy with what we believe our addressee already knows or expects. 
However, this design process cannot guarantee that our linguistic contributions will be completely unambiguous to those who interpret them~\cite{piantadosi2012communicative}.
When an addressee identifies ambiguity and suspects that a critical misunderstanding has occurred or might occur, they can initiate repair~\cite{schegloff1977preference}, for example by asking a clarification question~\cite{clark1991grounding}.
This allows the conversation participants to establish a shared understanding before either of them takes any nonlinguistic action.
As people increasingly communicate with computational systems through natural language interfaces, it is critical that we develop such interfaces with the capacity to recognize uncertainty about the user's intents and seek clarification when needed \cite{horvitz1999principles}.

\begin{figure}[t]
    \centering
    \includegraphics[width=0.75\linewidth]{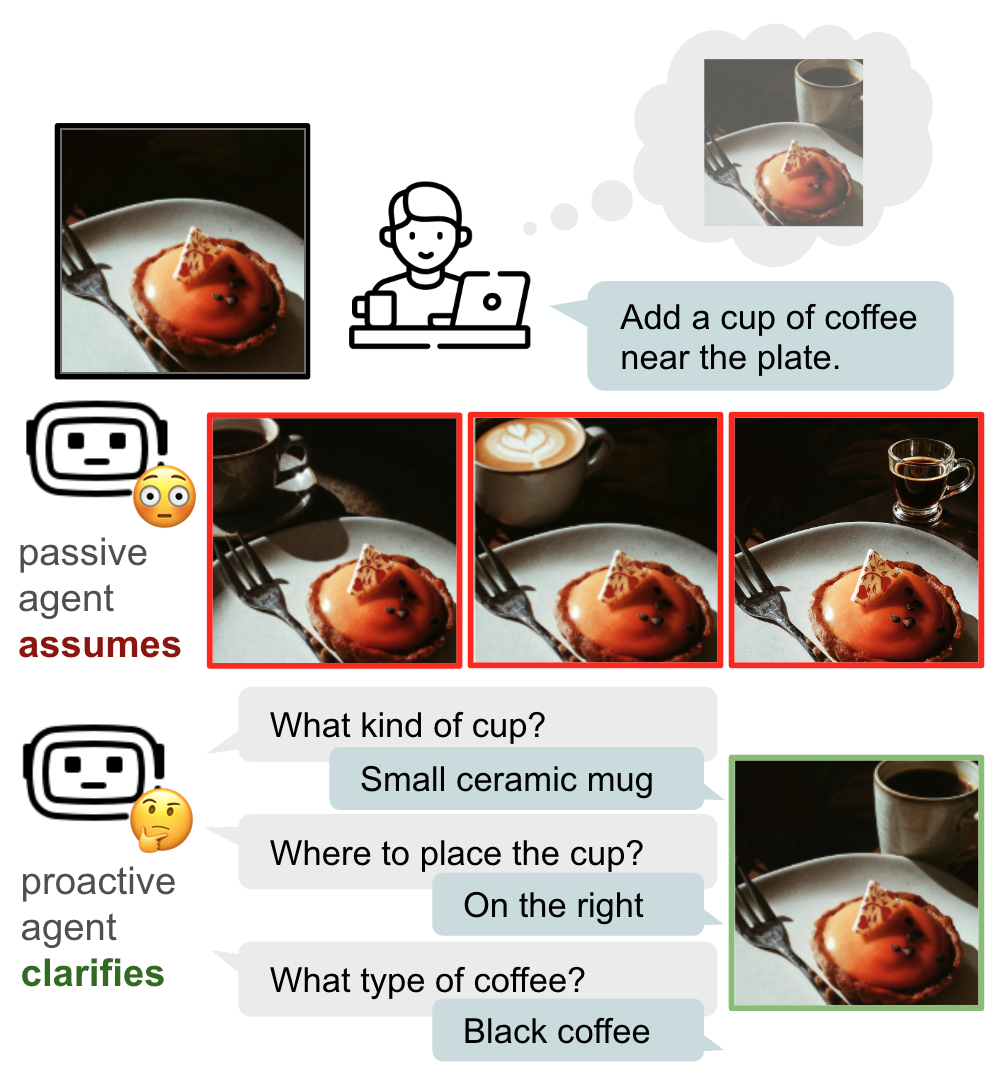}
    \caption{\textbf{Proactive clarification for image editing.} Passive agents assume an interpretation of an ambiguous edit request, which may not match the user's intent, and thus require further correction. Proactive agents clarify before editing, allowing users to guide these choices and better align the result with their intent.}
    \label{fig:teaser}
\end{figure}

\begin{figure*}[h!]
    \centering
    \includegraphics[width=\linewidth]{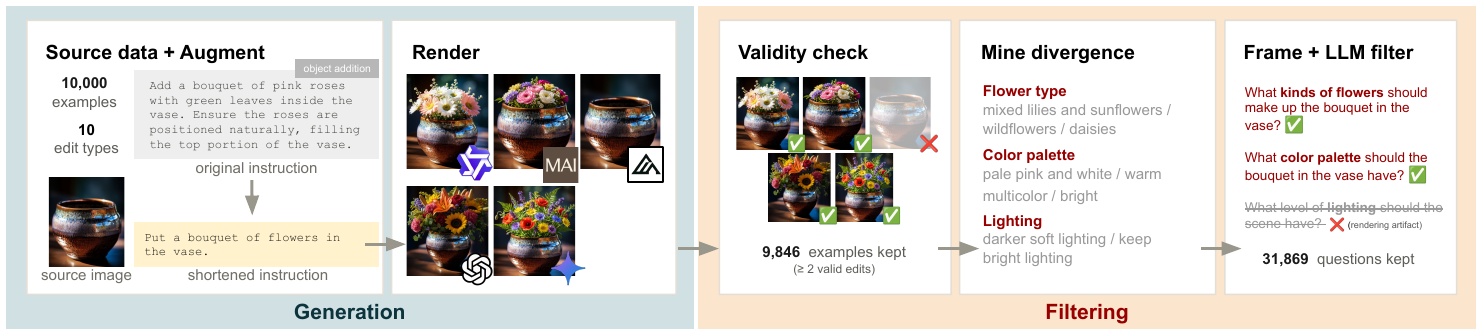}
     \caption{\textbf{Generation pipeline for \dataset.} We shorten edit instructions from source datasets and generate edits with five image editors, keeping examples with at least two valid renders. Then, we identify diverging attributes and turn them into clarification questions, filtering out rendering artifacts, irrelevant details, and details already specified in the instruction.}
    \label{fig:pipeline}
\end{figure*}

This challenge is particularly relevant to instruction-guided image editing, where users communicate visual preferences through natural language instructions. A user may have a specific outcome or a rough visual imagery in mind, while only providing a short editing instruction. As illustrated in \autoref{fig:teaser}, different image editing models may interpret the same edit request differently, producing different edited images. Even if each output is equally valid according to the user's ambiguous prompt, any of them might actually fail to match the user's unstated preferences. This passivity of existing image editing systems, where ambiguity is not explicitly clarified with the user, may lead to a frustrating user experience.
Instead, proactive clarification would give users an opportunity to refine their instructions without requiring multiple rounds of correction and regeneration.

In this paper, we study the behavior of existing VLMs as proactive clarification agents for image editing and train \agent to learn \emph{what} and \emph{when} to clarify. 

For training and evaluating clarification agents for image editing, we introduce \dataset, a dataset with 31,869 clarification questions from 9,846 examples across 10 edit types. 
We construct clarification questions from differences among actual edited images produced by five image editing models for the same source image and instruction, grounding questions in alternative interpretations without requiring a predefined target edit.

A good clarification agent should ask questions that recover relevant, unresolved preferences about the edit request, letting users guide the decisions they care about without having to specify everything in advance. Additionally, the agent should learn when clarification is needed. \emph{Underasking} leaves relevant preferences unresolved, while \emph{overasking} produces clarification even when the instruction is already sufficiently specified. 
We evaluate what to clarify through precision, recall, and $F_1$ score based on the dataset's clarification questions, and when to clarify through ask rates on ambiguous and clear requests. 
Using \dataset, we find that most existing state-of-the-art VLMs lack proactivity when prompted to ask clarification questions for an image edit request, often miss necessary questions, and struggle to determine when clarification is needed.

We train \agent through supervised fine-tuning, reinforcement learning with GRPO~\cite{shao2024deepseekmath}, and data augmentation to learn what and when to clarify. It achieves an $F_1$ score of 0.74 on questions asked, higher than all zero-shot baselines evaluated, asking on 96\% of ambiguous requests and only 14\% of clear ones. In evaluation with a VLM simulated user across three image editors, incorporating \agent's clarifications yields 82.7\% intent achievement rate and EditScore~\cite{luo2026editscore} of 8.12, compared to 56.8\% and 7.55, while keeping the downstream image editors unchanged.

Our contributions are as follows:
\begin{itemize}
    \item We introduce \dataset, a large-scale clarification dataset for image editing, constructed by mining attribute-level differences across five image editor outputs (\autoref{sec:dataset}).
    \item We train \agent, a clarification agent that proactively asks clarification questions relevant to the edit only when necessary (\autoref{sec:text-eval}).
    \item We show that better clarification improves downstream edits: \agent raises intent achievement from 56.8\% to 82.7\%, and EditScore \cite{luo2026editscore} from 7.55 to 8.12 over the non-clarifying baseline (\autoref{sec:render-eval}).
\end{itemize}

%% file: sec/02_related.tex
\section{Related Works}
\paragraph{Text-based image generation and editing.}
Text-to-image (T2I) diffusion models established the use of natural language captions as guidance for producing images \cite{rombach2022high,saharia2022photorealistic}. Instruction-guided editing models \cite{brooks2023instructpix2pix,sheynin2024emu} directly edit an image, conditioning on a user's edit prompt.
More recent approaches use language models to expand high-level requests into visually grounded editing instructions~\cite{fu2024guiding}, reason about object attributes and spatial relations to identify the object to be edited \cite{huang2024smartedit}, or translate abstract requests into specific editing operations~\cite{iakovleva2024specify}. Agent-based approaches decompose edit implementation into planned tool calls ~\cite{wang2024genartist} or iterative atomic edits guided by visual feedback~\cite{zeng2026mira}. 
Yet, these systems passively assume or infer the intents behind the instructions, which may still lead to edits that do not align with the user's actual preferences. Our work focuses on proactively eliciting these preferences before executing an edit.

\paragraph{Resolving ambiguity via clarification.}
Ambiguity can support efficient communication when context helps recover the intended meaning~\cite{piantadosi2012communicative}. Clarification helps interlocutors establish shared understanding when language leaves the intent underspecified~\cite{clark1991grounding}. 
Prior work guides \emph{what} to clarify using candidate solutions for code generation~\cite{kobalczyk2025active} or the expected value of clarification in technical support and tool use~\cite{rao2018learning,suri2026structured}.
Models also determine \emph{when} to ask by estimating intent uncertainty in question answering, natural language inference, and translation~\cite{zhang2025clarify}, modeling future conversation turns \cite{zhang2025modeling}, and classifying ambiguity by few-shot prompting \cite{kuhn2022clam}. In visual question answering, Cao et al.~\cite{cao2026clarify} trained a classifier to decide whether to respond with an answer or a clarification question.

For training and evaluation, some approaches construct underspecified requests by withholding known details for the model to recover through clarification \cite{zhao2026and,cherep2026learning,zhang2025asktoact}.
The closest works study clarification for image generation, through constructing a belief graph inferred by an LLM from the user request to guide clarification \cite{hahn2024proactive} and learning to recover details withheld from complete descriptions of a target image \cite{cherep2026learning}. In our work, we identify potential clarification needs in image editing by comparing edits from different models. This grounds questions in alternative interpretations observed in actual edit outputs, without relying on a predefined target edit.

%% file: sec/03_dataset.tex
\begin{figure*}[t!]
    \centering
    \includegraphics[width=\linewidth]{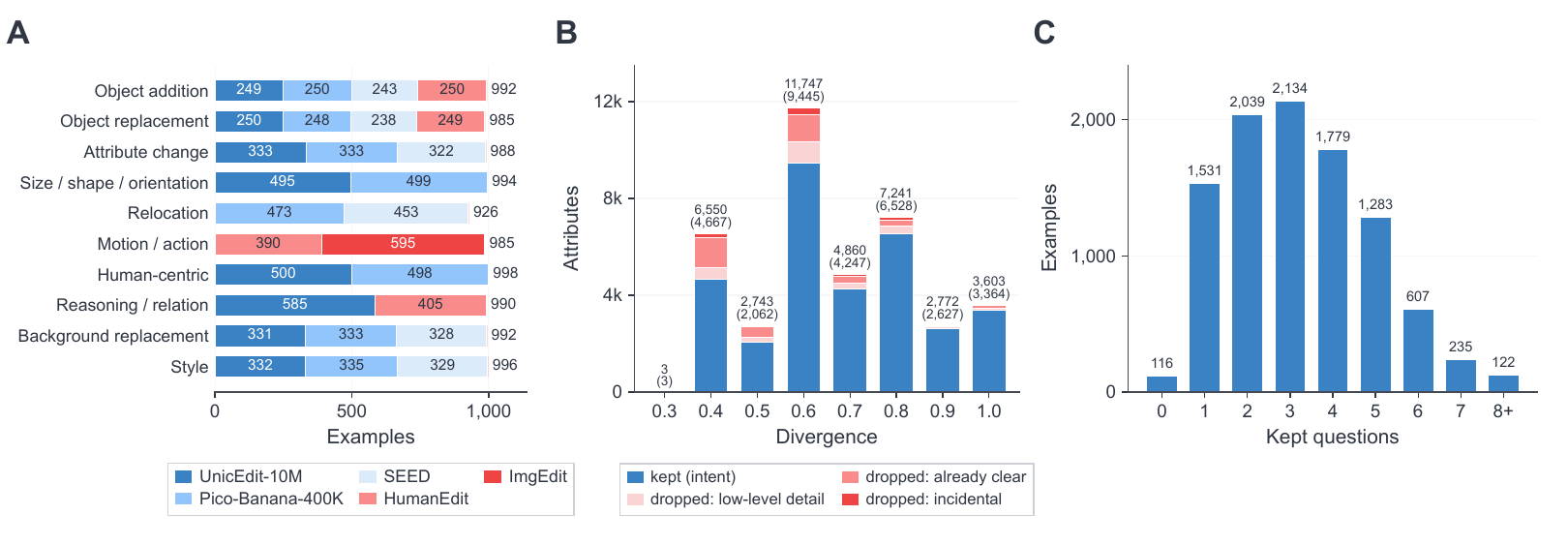}
    \caption{\textbf{Data statistics from \dataset.} 
    \textbf{(A)} Source dataset composition across 10 edit types.  
    \textbf{(B)} Attribute divergence across editor renders, colored by filtering result. Higher divergence indicates greater disagreement across editors on an attribute. Labels above bars show the total number of attributes in each bin, with the number of kept attributes in parentheses. 
    \textbf{(C)} Distribution of kept clarification questions for each example.}
    \label{fig:stats}
\end{figure*}

\section{\dataset Dataset} \label{sec:dataset}

To train and evaluate clarification agents for what and when to clarify in image editing, we introduce \dataset, a dataset that contains 9,846 editing examples across 10 diverse edit types from five source datasets (Figure~\ref{fig:stats}A). Each example contains a source image, an edit instruction, a set of clarification questions (e.g., ``\textit{What color should the shirt be?}'') each paired with an associated attribute (e.g., ``\texttt{shirt\_color}''), and a reference target image, comprising a total of 31,869 clarification questions. The dataset is split into 85\% for training, 5\% for validation, and 10\% for testing, balanced on the number of questions and distribution of edit types.

\subsection{Generation Pipeline}
\dataset is generated in a four-step pipeline illustrated in \autoref{fig:pipeline}.
We first sample edit instructions from existing image editing datasets, then use existing image editing models to render candidate executions of the instructions. We then automatically identify the attributes upon which the set of rendered images varies, and use these to generate clarification questions corresponding to these attributes.\footnote{
\autoref{app:prompts} contains the prompts used in the generation pipeline.}

\paragraph{Sampling.} We sample 10,000 tuples of source image, edit instruction, and target image across 10 edit types from five image-editing datasets: UnicEdit-10M \cite{ye2026unicedit}, Pico-Banana-400K \cite{qian2026pico}, SEED \cite{shi2024seededit}, HumanEdit \cite{bai2024humanedit}, and ImgEdit \cite{ye2026imgedit}. We define the edit types by merging the source datasets' category labels into 10 higher-level categories. For each edit type, we draw an equal number of examples from each available source dataset (2–4 datasets per type). Each edit instruction is rewritten into a concise, underspecified request using GPT-5.4. As some source instructions contain detailed, LLM-generated captions, the rewrite preserves the main goal of the edit but omits or generalizes over-specific values. The target images are not used in the generation pipeline, and only serve as a reference during evaluation. 

\paragraph{Rendering.} For each example, we obtain renders using the shortened edit instruction from five distinct image editing models: GPT-Image-2 \cite{openai2026gptimage2}, FLUX.1 Kontext \cite{labs2025flux}, Wan 2.7 Pro \cite{wan2025wan}, Gemini 3 Pro Image \cite{google2025gemini3proimage}, and MAI-Image-2.6 \cite{microsoft2026maiimage}. Renders that fail to follow the edit instruction are filtered out. For example, for object addition, a render passes if the object specified in the instruction is added, but fails if no edit is made or a different object is added. Different interpretations of unspecified details are allowed, e.g., added objects with different colors are considered valid if the instruction does not specify a color.
Only examples that have at least 2 valid renders are kept, leaving 9,846 examples.

\paragraph{Mining diverging attributes.} Each valid render is a different interpretation of the edit request. We use GPT-5.4 to identify attributes that vary among the renders, recording both the attributes (e.g., ``\texttt{shirt\_color}'') and what values each model's render took (e.g., \textit{green}, \textit{yellow}, etc.). These differences indicate which attributes were underspecified by the edit instruction that ought to be clarified by the user. 

\paragraph{Generating clarification questions.} For each attribute, we prompt GPT-5.4 to generate a clarification question in English. We use GPT-5.4 to merge questions that can be answered by the same response and filter out questions about low-level details, incidental artifacts from rendering (e.g., exposure, lighting, or resolution), and choices that are already clear in the request  (e.g., details explicitly requested or regions unrelated to the request implied to be unchanged). 31,869 questions are kept (83.0\%) in \dataset.

\subsection{Statistics and Diversity}

\paragraph{Attribute divergence.} 
\dataset captures varying degrees of disagreement among image editors. It comprises 32,943 attributes represented by 31,869 clarification questions, as a single question may cover multiple similar attributes due to merging. 
We calculate the divergence $D$ of each attribute $a$ among $N$ valid renders using \autoref{eq:divergence}:
\begin{equation}
  D(a) \;=\; \frac{1 - \sum_{k=1}^{K} p_k^2}{1 - 1/N} \in (0,1],
  \label{eq:divergence}
\end{equation}
where $K$ is the number of distinct values the renders take on the attribute $a$, and $p_k$ is the fraction of renders taking the $k$-th value. 
The distribution is shown in Figure~\ref{fig:stats}B. The kept attributes have a mean divergence of 0.69$\pm$0.18, and 10.2\% have a divergence score of 1, i.e., each valid render expresses a different value for the attribute. For example, for ``Add some birds flying above the grassland,'' all five renders used different bird counts ($D=1$), while four added dark-colored birds and one added light-colored birds ($D=0.4$).

\paragraph{Number of questions.} Examples in \dataset span a wide range of ambiguity levels. The number of clarification questions per example ranges from 0 to 12, with 3.24$\pm$1.70 questions on average (Figure~\ref{fig:stats}C). 9.8\% of the examples have 6+ questions, while 1.2\% have none, i.e., edit requests that did not lead to renders with meaningful differences.
The number of clarification questions also varies with edit type. Additions and replacements of entirely new content leave the most decisions open (\texttt{object\_add}: 4.52 per example; \texttt{background\_replace}: 4.13), while editing the state of existing content requires fewer clarifications (\texttt{size/shape/orientation}: 2.75; \texttt{motion/action}: 2.18).


%% file: sec/04_method.tex
\section{Experimental Setup}
\label{sec:exp-setup}
\subsection{Task Formulation}
Given a source image $I$ and an edit instruction $p$, we prompt a clarification model to output a list of clarification questions $Q = \{q_1, \ldots, q_m\}$ to resolve ambiguities in the user's edit instruction. 
If $p$ is sufficiently specified and no further clarification is needed, the model should abstain from asking questions and output an empty list $Q=\varnothing$.

Our evaluation focuses on two dimensions of quality: quality of the generated questions (\autoref{sec:text-eval}), and downstream impact of asking such questions on the image editing task (\autoref{sec:render-eval}).
To directly evaluate question quality, we treat \dataset's annotated clarification questions as the gold question set $Q^\star$.
Our main metric is the $F_1$ score between the generated question set $Q$ and the target question set $Q^\star$:
\begin{equation}
\label{eq:f1}
F_1(Q,Q^\star)=
\begin{cases}
1, & |Q|=|Q^*|=0,\\[4pt]
\dfrac{2|M|}{|Q|+|Q^*|}, & \text{otherwise}.
\end{cases}
\end{equation}
$M$ is the set of questions that appear both in $Q$ and $Q^\star$, identified by using a language model to map each generated question $q_j \in Q$ to at most one gold question in $Q^\star$.
We additionally report precision ($\mathrm{P}$), the fraction of asked questions matched with gold, $|M|/|Q|$, for $|Q|>0$; and recall ($\mathrm{R}$), the fraction of gold questions covered, $|M|/|Q^*|$, for $|Q^*|>0$.

To evaluate the downstream impact of asking the generated questions, we incorporate answers from a VLM-based simulated user into the instruction before passing it to an image editor.


\subsection{Models}
We evaluate 9 VLMs on the \dataset test set as zero-shot clarification baselines. Six are proprietary frontier models, with a pair of high- and low-capability variants from each of three model families (GPT-5.4/GPT-5.4-mini \cite{openai2026gpt54}, Claude-Opus-5 \cite{anthropic2026opus5}/Claude-Haiku-5.5 \cite{anthropic2026haiku55}, and Gemini-4-Argon \cite{google2026gemini4argon}/Gemini-3.8-Flash \cite{google2026gemini38flash}). We also evaluate three open-weight models: Qwen3-VL-8B-Instruct \cite{bai2025qwen3}, Gemma-4-E4B-it \cite{team2026gemma}, and Kimi-VL-A3B-Instruct \cite{team2025kimi}.

\subsection{Training} \label{sec:training}

We experiment with supervised fine-tuning (SFT) the three open-weight models using LoRA \cite{hu2021lora} using the \dataset training set.
For Qwen3-VL-8B-Instruct, which resulted in the best SFT model, we also experiment with further fine-tuning using reinforcement learning~\cite[GRPO; ][]{shao2024deepseekmath}.\footnote{ \autoref{app:training} contains additional training and compute details.}

\paragraph{Data augmentation for selective clarification.}\label{subsec:data-aug}
We define \textit{clear} examples as those with no gold clarification questions in our dataset ($|Q^\star|=0$), and \textit{ambiguous} examples as those with at least one ($|Q^\star|>0$).
Since only 1.2\% of the dataset are clear examples, we augment this subset with fully clarified versions of the ambiguous examples to teach models when to abstain from asking, and to better evaluate such model behavior.

We sample around 10\% of the underspecified examples from each edit type, use GPT-5.4 to answer all the gold clarification questions based on a randomly selected editor render from the generation pipeline, and rewrite the original instruction to incorporate the answers. Because unconstrained rewrites add 4.5 words per answer incorporated into the prompt on average, it may introduce a \textit{length bias} in the trained models. Thus, we limit each rewrite to a maximum of two words beyond the original edit instruction. We filter and keep rewrites that contain all the answers and preserve the original instruction's details.

In addition, we use partial augmentation to mitigate \textit{style bias} to prevent models from learning to abstain solely on rewritten instructions. For each augmented example with $|Q^\star|\geq2$, we sample $k\sim\operatorname{Unif}\{1,\ldots,|Q^\star|-1\}$ and rewrite the original instruction with all but $k$ gold questions answered, following the same procedure.
Overall, augmentation increased the percentage of fully specified instructions from 1.2\% to 9.73\%.\footnote{\autoref{app:augmentation} includes ablations of augmentation methods.}

\paragraph{Reinforcement learning.}
For GRPO, we use $F_1$ as the reward (\autoref{eq:f1}).
To compute the reward, we use Qwen3.8-27B with thinking disabled to map each generated question to at most one gold question.
One-to-one matching penalizes duplicated questions and allows a compound question to match at most one gold question, i.e., penalizing both repeated questions and broad, non-atomic questions.
On an ambiguous example, this gives a reward of 0 if the model asks no questions ($|Q|=0$). 
On a fully specified example ($|Q^*|=0$), this gives a reward of 1 if the model asks no questions, and 0 otherwise. 
We also evaluated alternative reward designs, which yielded similar or lower performance (see \autoref{app:reward}).

%% file: sec/05_text_eval.tex
\section{Are models asking the right questions?} \label{sec:text-eval}

\subsection{Metrics}
We evaluate the models' question-asking behavior based on three aspects:
\textbf{(1) question count}, the average number of questions asked per example on the standard test set ($N=985$); 
\textbf{(2) question quality}, the mean per-example $F_1$ score of the asked questions against the gold questions (\autoref{eq:f1} with GPT-5.4 as judge for matching questions), evaluated only on ambiguous examples ($|Q^*| > 0$) in the standard test set ($N=973$);
\textbf{(3) ask rate}, the proportion of underspecified and clear (fully specified) examples on which the model asks at least one question, measured on the augmented test set.

\subsection{Results}

\definecolor{askgood3}{HTML}{3B82C4}
\definecolor{askgood2}{HTML}{93C5FD}
\definecolor{askgood1}{HTML}{DCEBFA}
\definecolor{askmid}{HTML}{F7F7F7}
\definecolor{askbad1}{HTML}{FAD4D4}
\definecolor{askbad2}{HTML}{F98B8B}
\definecolor{askbad3}{HTML}{EF4444}

\begin{table}[t!]
    \centering
    \setlength{\tabcolsep}{3pt}
    \footnotesize
    \caption{\textbf{Clarification question evaluation.}  Question-quality metrics are measured on ambiguous examples in the standard test set ($N=973$), judged by GPT-5.4. Ask rates are measured on the augmented test set ($N_\mathrm{clear}=111$, $N_\mathrm{ambiguous}=1005$). Average questions per example is measured on the standard test set ($N=985$). $^{aug}$ denotes models trained on augmented data (\autoref{subsec:data-aug}). GRPO models are initialized from the corresponding LoRA checkpoint with the lowest validation loss. Best and second-best results are \textbf{bolded} and \underline{underlined}, respectively. Ask rate columns are shaded from better (\textcolor{askgood3}{blue}) to worse (\textcolor{askbad3}{red}) on a 0--100\% scale.}
    \begin{tabular}{@{}l ccc cc c@{}}
        \toprule
        & \multicolumn{3}{c}{\textbf{Question quality}} & \multicolumn{2}{c}{\textbf{Ask rate}} & \\
        \cmidrule(lr){2-4}\cmidrule(lr){5-6}
        \textbf{Model} & \textbf{F1} & \textbf{Prec.} & \textbf{Rec.} & \textbf{Clear} $\downarrow$ & \textbf{Amb.} $\uparrow$ & \textbf{Q/ex} \\
        \midrule
        \multicolumn{7}{@{}l}{\textit{Zero-shot models}} \\
        \textbf{GPT-5.4} & 0.29 & \textbf{0.92} & 0.24 & \cellcolor{askgood2!35!askgood1}16\% & \cellcolor{askmid!85!askbad1}46\% & 0.76 \\
        \textbf{GPT-5.4-mini} & 0.25 & 0.86 & 0.21 & \cellcolor{askgood1!85!askmid}29\% & \cellcolor{askmid!72!askbad1}43\% & 0.74 \\
        \textbf{Gemini-4-Argon} & 0.46 & 0.81 & 0.40 & \cellcolor{askgood1!52!askmid}37\% & \cellcolor{askgood2!7!askgood1}77\% & 1.57 \\
        \textbf{Gemini-3.8-Flash} & 0.45 & 0.82 & 0.38 & \cellcolor{askgood1!13!askmid}47\% & \cellcolor{askgood2!13!askgood1}78\% & 1.39 \\
        \textbf{Claude-Opus-5} & 0.66 & 0.66 & 0.73 & \cellcolor{askbad1!29!askbad2}93\% & \cellcolor{askgood2!97!askgood1}\underline{99\%} & 3.27 \\
        \textbf{Claude-Haiku-5.5} & 0.44 & 0.82 & 0.38 & \cellcolor{askmid!98!askbad1}50\% & \cellcolor{askgood1!82!askmid}71\% & 1.39 \\
        \textbf{Gemma-4-E4B} & 0.16 & \underline{0.88} & 0.12 & \cellcolor{askgood2!10!askgood1}23\% & \cellcolor{askmid!29!askbad1}32\% & 0.43 \\
        \textbf{Kimi-VL-A3B} & 0.09 & 0.51 & 0.07 & \cellcolor{askgood2!50!askgood1}\textbf{13\%} & \cellcolor{askmid!13!askbad1}28\% & 0.38 \\
        \textbf{Qwen3-VL-8B} & 0.12 & 0.84 & 0.10 & \cellcolor{askgood2!35!askgood1}16\% & \cellcolor{askbad1!75!askbad2}19\% & 0.45 \\
        \midrule
        \multicolumn{7}{@{}l}{\textit{Fine-tuned models}} \\
        \textbf{Gemma-4-E4B} +LoRA & 0.72 & 0.75 & \underline{0.74} & \cellcolor{askbad1!0!askbad2}100\% & \cellcolor{askgood2!100!askgood1}\textbf{100\%} & 3.25 \\
        \textbf{Kimi-VL-A3B} +LoRA & 0.71 & 0.76 & 0.72 & \cellcolor{askbad1!4!askbad2}99\% & \cellcolor{askgood2!98!askgood1}\textbf{100\%} & 3.08 \\
        \textbf{Qwen3-VL-8B} +LoRA & \underline{0.73} & 0.76 & \textbf{0.75} & \cellcolor{askbad1!22!askbad2}95\% & \cellcolor{askgood2!100!askgood1}\textbf{100\%} & 3.20 \\
        \quad +GRPO & \textbf{0.74} & 0.81 & 0.73 & \cellcolor{askbad1!14!askbad2}96\% & \cellcolor{askgood2!100!askgood1}\textbf{100\%} & 2.89 \\
        \quad +LoRA$^{aug}$ & 0.70 & 0.77 & 0.71 & \cellcolor{askgood2!50!askgood1}\textbf{13\%} & \cellcolor{askgood2!82!askgood1}96\% & 3.01 \\
        \quad +GRPO$^{aug}$ (\textbf{\agent}) & \textbf{0.74} & 0.82 & 0.72 & \cellcolor{askgood2!42!askgood1}\underline{14\%} & \cellcolor{askgood2!84!askgood1}96\% & 2.82 \\
        \bottomrule
    \end{tabular}
    \label{tab:asker-eval}
\end{table}

\paragraph{Most zero-shot models lack proactivity and miss necessary clarifications.}
As shown in \autoref{tab:asker-eval}, most zero-shot models rarely ask any questions (0.38--1.57 questions per example) and ask for clarification on only 19--78\% of ambiguous examples. They also achieve low question recall (0.07--0.40), missing the necessary clarifications.
GPT-5.4 achieves the highest precision (0.92) but only 0.24 recall, suggesting that it is asking relevant questions but still not asking all necessary questions.
Claude-Opus-5 is an exception, achieving the highest zero-shot $F_1$ (0.66) and recall (0.73), with 3.27 questions per example on average. However, it also asks questions on 93\% of fully specified examples, indicating that it cannot differentiate between clear and ambiguous examples and asks almost regardless of whether clarification is needed.
Thus, none of the zero-shot baselines can achieve both high-quality clarification and proactive yet efficient question-asking behavior.

\paragraph{Supervised fine-tuning improves question quality but
leads to overasking.}
LoRA fine-tuning significantly improves question quality across all three open models, increasing $F_1$ from 0.09--0.16 to 0.71--0.73, exceeding the strongest closed model's zero-shot performance (0.66). This improvement mainly comes from increased recall and more questions asked per example on average. However, fine-tuned models ask questions on almost all examples regardless of whether clarification is actually needed.

\begin{figure}[t]
    \centering
    \includegraphics[width=0.7\linewidth]{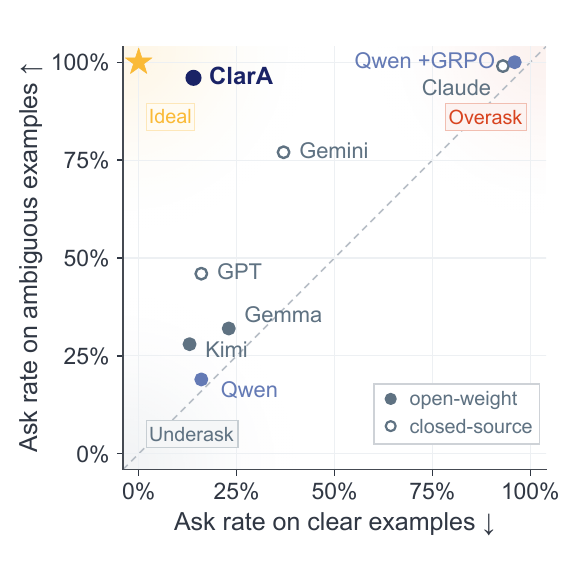}
    \caption{\textbf{Knowing when to clarify.}
    Each point shows a model's ask rates on clear and ambiguous examples in the augmented test set. The star marks the ideal behavior: never asking on clear examples and only asking on ambiguous examples. Models closer to the diagonal struggle to discriminate between ambiguous and clear examples. The closed-source models illustrated are: GPT-5.4, Gemini-4-Argon, and Claude-Opus-5.}
    \label{fig:ask-discrimination}
\end{figure}

\paragraph{GRPO improves question quality and efficiency but does not resolve overasking.}
For Qwen3-VL-8B-Instruct, GRPO improves $F_1$ from 0.73 to 0.74 while reducing the average number of questions asked from 3.20 to 2.89 per example, with similar ask rates. This means that the GRPO model learns to ask \textit{better} and \textit{fewer} questions.
However, as illustrated in \autoref{fig:ask-discrimination} (upper right corner), it struggles to discriminate between ambiguous and clear examples. It overasks on clear examples with a high ask rate of 96\%, indicating that deciding when to ask vs. not ask remains a challenge.

\paragraph{Augmented training data teaches models when \textit{not} to ask.} 
As visualized in \autoref{fig:ask-discrimination}, training Qwen3-VL-8B-Instruct with augmented data (\autoref{subsec:data-aug}) substantially improves its ability to differentiate ambiguous examples from clear ones, pushing it towards the ideal asking behavior (upper left corner, clarifying only when needed). 
Augmentation reduces the ask rate on clear examples from 95\% to 13\% with LoRA and from 96\% to 14\% with GRPO. Meanwhile, both augmented models still maintain a high ask rate on ambiguous inputs (96\%). 
Although there is a slight trade-off of -0.03 in $F_1$ for LoRA, GRPO recovers this loss and achieves the highest $F_1$ score, matching the non-augmented GRPO model (0.74), while learning when to ask or abstain.
GRPO$^{aug}$ also asks fewer questions per example than LoRA$^{aug}$ (2.82 vs.\ 3.01).
Together, augmentation reduces unnecessary clarification while preserving clarification on most ambiguous requests.
We select the augmented GRPO model as our final model, \agent, as it achieves the best balance in proactivity, question quality, and asking efficiency.

%% file: sec/06_render_eval.tex
\section{Does clarification improve edits?} \label{sec:render-eval}
\subsection{Evaluation Setup}
\paragraph{User simulator.} 
To test whether clarifying an ambiguous request before editing helps recover the intended outcome, we use the reference target images from the source datasets as concrete realizations of simulated user intent.
Given the source image, edit instruction, and reference target, GPT-5.4 is used as a user simulator to answer the clarification agent's questions based on the target image. If a question asks about a detail that is not visible in the reference target (e.g., shoe color when the person's feet are outside the frame), the simulator answers \texttt{None}, indicating no preference for that question.
Then, we rewrite the original instruction using GPT-5.4 to incorporate the clarified answers, and use this as input to an image-editing model. 

\paragraph{Models.}
We render the edits using three image editors with the highest validity rates during dataset construction: GPT-Image-2, Gemini 3 Pro Image, and MAI-Image-2.6.
We evaluate only ambiguous examples from the non-augmented test set ($N=973$), since intent achievement rate is undefined for examples with no gold clarification questions. As the baseline, we take the renders from the dataset generation pipeline, which are edits directly from the original underspecified instructions without rewriting.
As the oracle reference, we answer all gold questions from the dataset and generate edits from the resulting rewritten instructions.
We compare four clarification agents: Claude-Opus-5 (the best-performing closed-source model by question $F_1$), zero-shot Qwen3-VL-8B-Instruct, Qwen3-VL-8B-Instruct with LoRA$^{aug}$, and \agent.

\subsection{Metrics}
Different intents can produce very different amounts of visual change. For example, adding a small accessory may affect only a small region, while changing the background affects most of the image. Moreover, multiple visually different edits could satisfy the same user preference. Thus, plain visual similarity to the reference target does not directly measure whether an edit achieves the user's intended changes.

Instead, we measure \textbf{intent achievement rate}: the percentage of \textit{gold intents} achieved by the edit. For each example, we obtain the gold intents by having the user simulator answer all gold questions from \dataset based on the reference target. GPT-5.4 assigns a binary label to each intent based on whether it is achieved in the edit, and we calculate the percentage of gold intents achieved for each edit. We average the percentages across editors for each example, then across examples.

For comparison, we also report \textbf{EditScore} \cite{luo2026editscore}, a reward model for evaluating instruction-guided image editing. EditScore measures instruction following, consistency with the source image, and visual quality of the edit. We use EditScore-Qwen3-VL-8B-Instruct, evaluate each edit four times, and take the average score. Each evaluation takes the source image, rendered edit, and an edit instruction.
For each example, we use the same \textit{gold instruction} obtained by rewriting the original instruction with the answers to all gold questions, instead of the actual instruction used to generate each edit. 
In this way, all renders are evaluated against the same user preferences derived from the reference target.

\paragraph{Alignment with human judgments.}
We validate whether intent achievement aligns with human judgments of how well edits realize the preferences represented by the reference target. We conduct a study on Prolific with 300 edited image pairs sampled from 96 test examples (see \autoref{app:human} for study details).

We sample the pairs from four conditions: edits generated by the original ambiguous instruction, rewritten prompts based on clarification by zero-shot Qwen3-VL-8B-Instruct and \agent, and clarification using all gold questions.
The pairs are stratified by the absolute difference in number of achieved intents, with 75 pairs each for differences of 1, 2, 3, and 4 or more.
Each pair receives at least three votes, yielding 928 votes from 56 annotators.
Annotators see the source image, original edit instruction, reference target, and two edited images presented in random order. They are asked to select the edit that better satisfies the user preferences represented by the target image.

We measure inter-annotator agreement (IAA) using Krippendorff's $\alpha$ \cite{krippendorff2011computing} and alignment with human judgments using pairwise accuracy (percentage of pairs where the edit with more achieved intents is preferred by the human majority).
As shown in \autoref{tab:human-agreement}, overall IAA is $\alpha=0.51$, and  
the judge agrees with the human majority on 79\% of the pairs. 
Both IAA and judge accuracy increase with the difference in the number of achieved intents: $\alpha$ increases from 0.37 to 0.69 and accuracy increases from 60\% to 92\% from a difference of one intent to four or more. 
Close comparisons are more challenging, which may partly be due to the differences in how annotators interpret the intents, even when shown the same target image.
These results support that intent achievement is a useful metric that aligns with human judgment for measuring edit quality.

\begin{table}[t]
  \centering
  \setlength{\tabcolsep}{6pt}
  \footnotesize
  \caption{\textbf{Inter-annotator agreement and alignment with the judge.} Annotated across 300 pairs of edits with 928 human votes. Krippendorff's $\alpha$ \cite{krippendorff2011computing} measures inter-annotator agreement. Judge accuracy (\%) is the percentage of pairs for which the edit with more achieved intents is preferred by the human majority. Intent diff. is the difference in the number of achieved gold intents between the two edits.}
  \begin{tabular}{@{}lrr@{}}
    \toprule
    \textbf{Intent diff.} & \textbf{$\alpha$} & \textbf{Judge accuracy (\%)} \\
    \midrule
    1 & 0.37 & 60 \\
    2 & 0.46 & 83 \\
    3 & 0.51 & 83 \\
    4+ & 0.69 & 92 \\
    \midrule
    Overall & 0.51 & 79 \\
    \bottomrule
  \end{tabular}
  \label{tab:human-agreement}
\end{table}

\subsection{Results}
\begin{figure*}[ht!]
    \centering
    \includegraphics[width=0.9\linewidth]{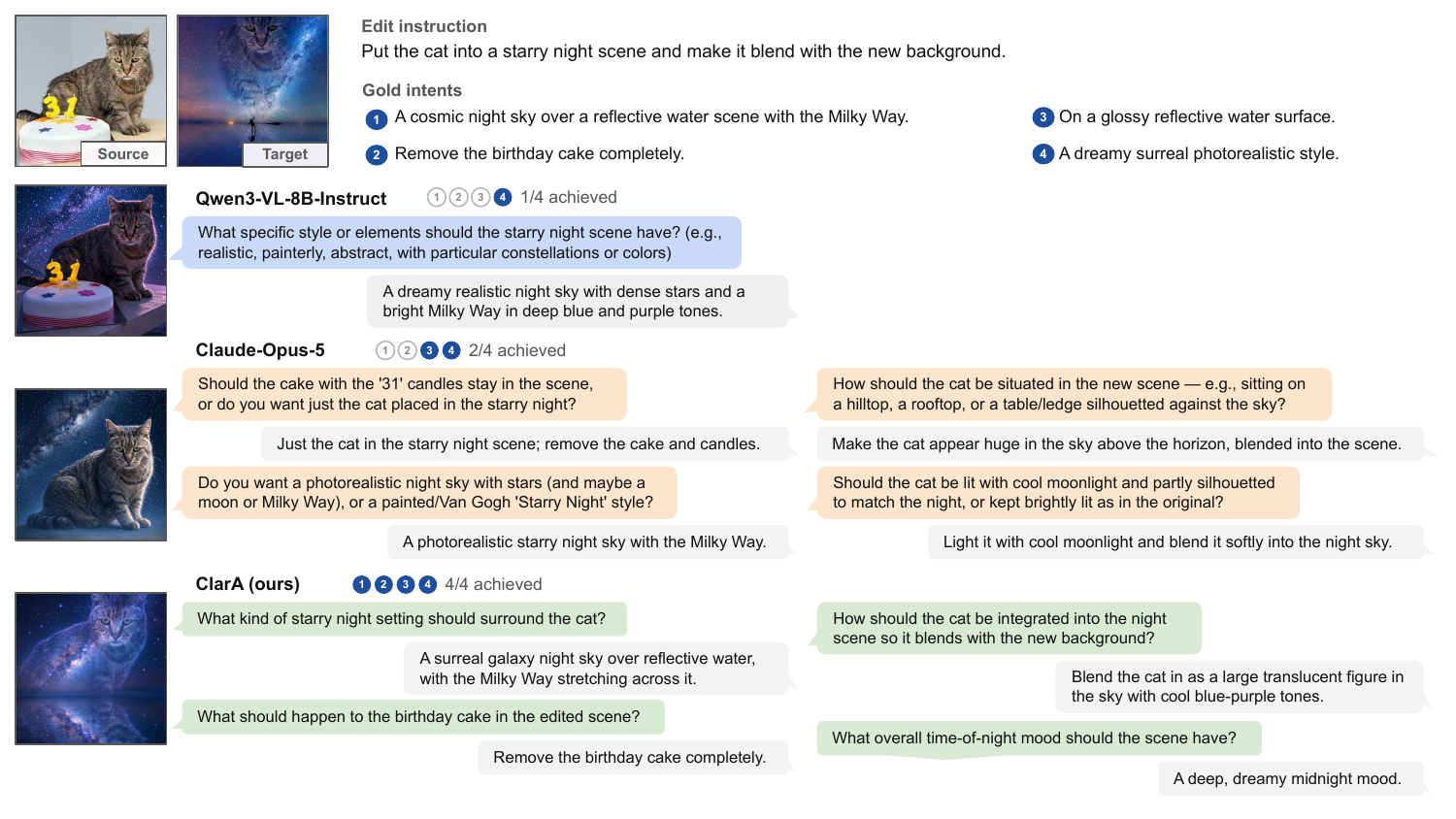}
    \caption{
        \textbf{Qualitative comparison of clarification agents.} \agent asks relevant clarification questions that elicit user intent and produce a better-aligned edit. Zero-shot Qwen3-VL-8B-Instruct does not clarify enough, while Claude's questions still leave some hidden intents unresolved. GPT-5.4 is used as the user simulator to answer the questions. All edits in this example are rendered using the same image editor (MAI-Image-2.6). More qualitative examples are provided in \autoref{app:examples}.
    }
    \label{fig:qualitative_comparison}
\end{figure*}

\paragraph{Asking better clarification questions improves the rendered edits.}
As shown in \autoref{tab:render-eval}, edits generated without clarification achieve only 56.8\% of gold intents, while answering all gold questions leads to a 92.6\% intent achievement rate in the final edit.
Among the evaluated clarification agents, \agent achieves the highest intent achievement rate at 82.7\%, substantially higher than the ambiguous prompt baseline (+25.9\%) and outperforming the Claude-Opus-5 baseline (+4.3\%). \autoref{fig:qualitative_comparison} shows a qualitative comparison of edits clarified by zero-shot Qwen3-VL-8B-Instruct, Claude-Opus-5, and \agent.

The improvement mostly comes from fine-tuning. Zero-shot Qwen's performance only exceeds the ambiguous prompt baseline by 6.1\%, and LoRA$^{aug}$ raises intent achievement rate from 62.9\% to 81.8\%, with GRPO$^{aug}$ further increasing it to $82.7\%$.
EditScore results yield the same ranking across the clarification agents evaluated, with \agent achieving the highest score of 8.12, compared to 7.55 for the ambiguous prompt baseline and 8.28 for the oracle asking all gold questions.

Taken together, our results show that stronger clarification agents produce more informative instructions that improve intent alignment across different image editors without modifying the editors themselves.

\definecolor{gain}{HTML}{1A7F37}
\newcommand{\gain}[1]{{\scriptsize\color{gain}#1}}

\begin{table}[t]
  \centering
  \setlength{\tabcolsep}{3pt}
  \small
    \caption{\textbf{From clarification to the edited image.}
    Intent achievement rate and EditScore for edits generated by three
    image editors under different clarification conditions.
    \textcolor{gain}{Green} values show improvements over the original
    ambiguous-instruction baseline.
    Best and second-best non-oracle results are \textbf{bolded}
    and \underline{underlined}, respectively.}
  \begin{tabular}{@{}l r@{~}l r@{~}l@{}}
    \toprule
    \textbf{Clarification agent} & \multicolumn{2}{c}{\textbf{Intent achieved (\%)}} & \multicolumn{2}{c}{\textbf{EditScore}} \\
    \midrule
    Ambiguous prompt & 56.8 &  & 7.55 &  \\
    \specialrule{\lightrulewidth}{1pt}{2pt}
    Claude-Opus-5 & 78.4 & \gain{+21.6} & 8.09 & \gain{+0.54} \\
    Qwen3-VL-8B-Instruct & 62.9 & \gain{+6.1} & 7.77 & \gain{+0.22} \\
    \quad +LoRA $^{aug}$ & \underline{81.8} & \gain{+25.0} & \underline{8.11} & \gain{+0.56} \\
    \quad +GRPO $^{aug}$ (\textbf{\agent}) & \textbf{82.7} & \gain{+25.9} & \textbf{8.12} & \gain{+0.57} \\
    \midrule
    Gold questions & 92.6 & \gain{+35.8} & 8.28 & \gain{+0.73} \\
    \bottomrule
  \end{tabular}
  \label{tab:render-eval}
\end{table}

%% file: sec/07_discussion.tex
\section{Discussion and Conclusion}
In this work, we introduce \dataset, a large-scale dataset of 31,869 clarification questions across 9,846 image editing examples, grounded in diverging interpretations of image editing requests. Our experiments show that zero-shot state-of-the-art models often lack the proactivity to ask clarification questions when there is ambiguity. Through supervised fine-tuning, data augmentation, and GRPO, we train \agent to ask relevant questions while learning when to ask and when to abstain. These clarifications also improve downstream edits by making hidden user preferences available to image editors.

Our findings suggest that the output diversity of image editing models provides a useful source for discovering ambiguity: differences across plausible edits reveal decisions left underspecified by a user instruction. 
More broadly, intent alignment requires acquiring preferences that cannot be reliably inferred from the user request alone. Proactive clarification allows users to control these decisions before the system commits to an interpretation. This improves the efficiency of an interactive editing system and reduces the cost of iterative refinement and regeneration. 

Capable clarification systems must also know when to ask. Without specifically teaching the models to learn when \textit{not} to ask by data augmentation, models overask on fully specified requests despite achieving high $F_1$ scores on the questions asked. Effective clarification should be able to ask for user preferences while avoiding unnecessary interaction.

Lastly, evaluation for image editing should accommodate user flexibility, as various visually different edits may satisfy the same user intents. Thus, intent achievement rate rather than visual similarity evaluates an edit by how much it has achieved what matters to the users.

\paragraph{Limitations and future work.}
We focus on clarification before the first editing attempt, while in practice, multiple rounds of refinement may still be needed. 
Although we use five editors from different model families to capture diverse interpretations, relying on output divergence can still miss ambiguities for which the models all made the same assumptions.
Furthermore, preferred levels of proactivity may differ based on the individual users or specific use cases. Users may also discover or revise their preferences through interaction. Future work could develop agents that adapt their clarification behavior over the course of interactions and support users' evolving editing intents.

\section{LLM Usage Statement}
The authors drafted the manuscript, and ChatGPT was used to check for typos and improve clarity. 
Claude Code and Codex assisted with implementing and running experiments. Critical scripts were manually inspected for correctness. All ideas, experiments, evaluation protocols, and analysis methods were developed by the authors.

%% file: sec/X_suppl.tex
\clearpage
\setcounter{page}{1}
\maketitlesupplementary
\appendix


\section{Training and Compute Details} \label{app:training}

\paragraph{Training.}

We fine-tuned Qwen3-VL-8B-Instruct, Gemma-4-E4B-it, and Kimi-VL-A3B-Instruct using LoRA provided by LLaMA-Factory \cite{zheng2024llamafactory}.
Adapters were applied to all language-model linear layers, while the vision tower and multimodal projector were frozen. 
Images were capped at 262,144 pixels. 
We trained for three epochs ($r=16$, $1\times10^{-4}$ learning rate).
For each model, the best checkpoints were selected by the lowest validation loss.

We trained GRPO using the best Qwen3-VL-8B-Instruct LoRA SFT checkpoints using Hugging Face TRL. We merged the SFT adapter and trained a fresh LoRA adapter on the language-model attention and MLP projections. 
We trained for one epoch (learning rate $5\times10^{-6}$, group size 8), initializing from its selected SFT checkpoint. 
GRPO used sampling temperature 1.0 and KL coefficient 0.02 relative to the initial SFT policy. We used $F_1$ score as defined in \autoref{sec:training} where question matching was judged by Qwen3.8-27B with thinking disabled and greedy decoding. 

Both SFT and GRPO used bfloat16, seed 42, and LoRA with rank 16, scaling factor 32, and no dropout. 
SFT used a batch size of 32 examples, a maximum sequence length of 4,096 tokens. It was trained for 3 epochs with a learning rate of $10^{-4}$, cosine decay, and 5\% warmup. Each SFT run used 4 A100 GPUs, and averaged 1.5 hours per run. 
GRPO used 6 prompts per batch with 8 rollouts each, a maximum completion length of 320 tokens. It was trained for 1 epoch with a learning rate of $5\times10^{-6}$, cosine decay, and 3\% warmup. Each GRPO run used 6 GPUs for the policy and 2 for the reward judge, taking approximately 9.4 hours on average.

\paragraph{Inference.}
All evaluations of zero-shot and trained open-weight models used vLLM \cite{kwon2023efficient} with greedy decoding, a 1,024-token output limit, and JSON-schema constraints. 
EditScore \cite{luo2026editscore} evaluation used the paper's EditScore-Qwen3-VL-8B-Instruct checkpoint. Results were averaged across four samples per example.

\paragraph{Compute.}
All training and local inference used bfloat16 on a single AWS p4de.24xlarge node with 8 NVIDIA A100 80GB GPUs. 
Dataset construction, evaluation judging, and the five image editors used hosted APIs.

\section{Data Augmentation Ablation} \label{app:augmentation}

We compare unconstrained, length-controlled, and source-matched augmentation to examine how augmentation design affects question quality and selective clarification. 
Our goal is to lower the ask rate on clear edit requests while preserving useful questions asked on ambiguous ones after training on the augmented data.

\subsection{Setups}
\paragraph{Unconstrained augmentation.} Within each dataset split and edit type, we randomly sample 10\% of examples each for full and partial augmentation. GPT-5.4 rewrites the prompt by integrating all clarification answers for full augmentation, or a subset for partial augmentation.

\paragraph{Length-controlled augmentation.} The rewritten prompt is restricted to at most 2 additional words beyond the original prompt length. We also added a check to ensure the rewrite preserves every detail in the original request.

\paragraph{Matched examples augmentation.} As described in \autoref{subsec:data-aug}, partial augmentation is based on the examples used for full augmentation with more than one clarification question. We apply the same length restriction and preservation check as above.

\subsection{Results}
As shown in \autoref{tab:qwen-augmentation}, GRPO without augmentation asks on 96.4\% of clear examples. Training with unconstrained full augmentation effectively reduces this rate to 26.1\%, with a slight trade-off in ask rate on ambiguous examples, which decreases from 100.0\% to 96.2\%.

\begin{figure}[t]
  \centering
  \includegraphics[width=0.9\columnwidth]{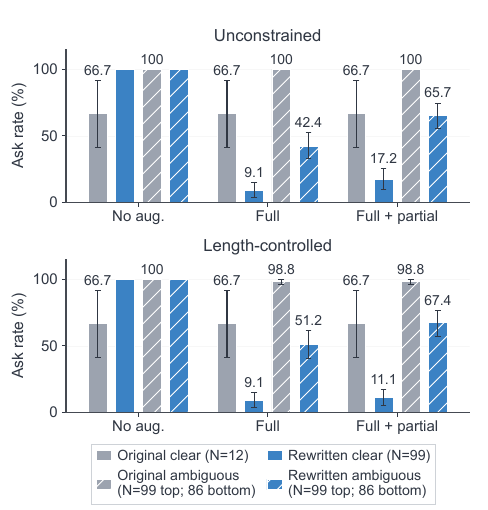}
  \caption{\textbf{Effect of partial augmentation on selective clarification.} All models shown are trained with GRPO. Gray bars show original inputs and blue bars show rewritten (augmented) examples. Solid bars are clear and hatched bars are ambiguous examples. Each panel uses its corresponding augmented test set. Error bars show 95\% bootstrap confidence intervals with 2,000 resamples.}
  \label{fig:partial-augmentation}
\end{figure}

\paragraph{Partial augmentation.}
To discourage the model from treating rewrite style itself as a signal to remain silent on any rewritten example, we additionally include partial augmentation that keeps some questions unanswered. 
For GRPO-trained models, adding partial augmentation increases the ask rate on ambiguous rewrites from 42.4\% to 65.7\% with unconstrained augmentation and from 51.2\% to 67.4\% with length-controlled augmentation (\autoref{fig:partial-augmentation}). Meanwhile, asking on clear rewrites increases from 9.1\% to 17.2\% and 11.1\% respectively. In both settings, we observe a larger increase on ambiguous rewrites. This means partial augmentation helps preserve useful clarification when a rewritten request still lacks information, while maintaining low ask rates for clear examples.

\paragraph{Controlling prompt length.}
Unconstrained full augmentation adds approximately 4.5 words per incorporated answer, making the prompt length a potential shortcut for the model to identify clear examples. Length-controlled rewriting reduces AUROC of predicting clear examples only by length from 0.80 to 0.52 in the augmented training set. With full and partial augmentation, length control reduces the ask rate on clear examples from 39.6\% to 17.1\% (-22.5\%), while the ambiguous ask rate only decreases from 98.3\% to 96.6\% (-1.7\%).

\paragraph{Matching source examples.}
Matched augmentation constructs full and partial rewrites from the same examples, such that models can learn to identify clear examples only based on how much specification they have rather than the prompt's content. On the matched augmented test set (\textit{Matched evaluation} section of \autoref{tab:qwen-augmentation}), matched training reduces the clear ask rate from 27.9\% to 12.6\% for SFT and from 17.1\% to 14.4\% for GRPO, despite slightly lowering ambiguous ask rates.

In general, data augmentation largely improved the model's discrimination between clear and ambiguous examples while keeping the question quality ($F_1$) relatively consistent. We still see some minor trade-offs where lowering ask rates on clear examples also lowers ambiguous ask rates. Training a separate controller or designing a targeted reward may close this gap, which we leave for future exploration.

\begin{table}[t!]
  \centering
  \setlength{\tabcolsep}{6pt}
  \footnotesize
  \caption{\textbf{Effect of data augmentation on Qwen3-VL-8B-Instruct.} Question quality is measured with $F_1$ on the original test set ($N=985$), judged by GPT-5.4. 
  Ask rates (\%) are based on the augmented test set: original examples with length-controlled (LC) rewrites. 
  Both sections contain 12 original clear examples and 99 full rewrites ($N_{\mathrm{clear}}=111$). 
  \emph{Standard evaluation} contains 973 original ambiguous examples and 86 partial rewrites ($N_{\mathrm{ambiguous}}=1059$). \emph{Matched evaluation} uses the same 973 original examples and 32 matched partial rewrites ($N_{\mathrm{ambiguous}}=1005$). 
  Bold and underlined values indicate the \textbf{best} and \underline{second-best} results within each section. 
  Ask rate columns are shaded from better (\textcolor{askgood3}{blue}) to worse (\textcolor{askbad3}{red}) on a fixed 0--100\% scale.}
    \begin{tabular}{@{}ll c cc@{\hspace{8pt}}}
    \toprule
    & &  & \multicolumn{2}{c}{\textbf{Ask rate}} \\
    \cmidrule(lr){4-5}
    \textbf{Augmented data} & \textbf{Training} & \textbf{F1} & \textbf{Clear} $\downarrow$ & \textbf{Amb.} $\uparrow$ \\
    \midrule
    \multicolumn{5}{@{}l}{\textit{Standard evaluation}} \\
    None & SFT & 0.72 & \cellcolor{askbad1!14!askbad2}96.4\% & \cellcolor{askgood2!99.6!askgood1}\underline{99.9\%} \\
     & GRPO & \textbf{0.74} & \cellcolor{askbad1!14!askbad2}96.4\% & \cellcolor{askgood2}\textbf{100.0\%} \\
    \addlinespace
    Unconstrained full & SFT & 0.70 & \cellcolor{askgood2!10!askgood1}22.5\% & \cellcolor{askgood2!80!askgood1}95.0\% \\
     & GRPO & 0.73 & \cellcolor{askgood1!96!askmid}26.1\% & \cellcolor{askgood2!85!askgood1}96.2\% \\
    Unconstrained full + partial & SFT & 0.71 & \cellcolor{askmid!98!askbad1}50.5\% & \cellcolor{askgood2!95!askgood1}98.8\% \\
     & GRPO & \underline{0.74} & \cellcolor{askgood1!42!askmid}39.6\% & \cellcolor{askgood2!93!askgood1}98.3\% \\
    \addlinespace
    LC full & SFT & 0.70 & \cellcolor{askgood2!39!askgood1}\textbf{15.3\%} & \cellcolor{askgood2!76!askgood1}94.1\% \\
     & GRPO & 0.73 & \cellcolor{askgood2!39!askgood1}\textbf{15.3\%} & \cellcolor{askgood2!80!askgood1}94.9\% \\
    LC full + partial & SFT & 0.72 & \cellcolor{askgood1!88!askmid}27.9\% & \cellcolor{askgood2!88!askgood1}97.1\% \\
     & GRPO & 0.73 & \cellcolor{askgood2!32!askgood1}\underline{17.1\%} & \cellcolor{askgood2!86!askgood1}96.6\% \\
    \midrule
    \multicolumn{5}{@{}l}{\textit{Matched evaluation}} \\
    None & SFT & 0.72 & \cellcolor{askbad1!22!askbad2}94.6\% & \cellcolor{askgood2!99.6!askgood1}\underline{99.9\%} \\
     & GRPO & \textbf{0.74} & \cellcolor{askbad1!14!askbad2}96.4\% & \cellcolor{askgood2}\textbf{100.0\%} \\
    \addlinespace
    LC full + partial & SFT & 0.72 & \cellcolor{askgood1!88!askmid}27.9\% & \cellcolor{askgood2!93!askgood1}98.2\% \\
     & GRPO & 0.73 & \cellcolor{askgood2!32!askgood1}17.1\% & \cellcolor{askgood2!90!askgood1}97.5\% \\
    Matched LC full + partial & SFT & 0.70 & \cellcolor{askgood2!50!askgood1}\textbf{12.6\%} & \cellcolor{askgood2!82!askgood1}95.5\% \\
     & GRPO & \underline{0.73} & \cellcolor{askgood2!42!askgood1}\underline{14.4\%} & \cellcolor{askgood2!84!askgood1}96.0\% \\
    \bottomrule
  \end{tabular}
  \label{tab:qwen-augmentation}
\end{table}

\section{Alternative Reward} \label{app:reward}
We experimented with question net value as an alternative reward to $F_1$ for GRPO training. This reward assigns unit credit to each matched question and a cost $c=0.5$ to each unmatched question. 

Let $Q$ be the set of questions asked by a model, $Q^*$ be the set of gold questions, and $M$ be the maximum one-to-one matching as described in \autoref{eq:f1}, we define the net-value reward as follows:

\begin{equation}
\label{eq:net_value}
R_{\mathrm{net}}(Q,Q^*)=
\max\left\{-2,\frac{|M|-c\bigl(|Q|-|M|\bigr)}{\max\{|Q^*|,1\}}\right\}.
\end{equation}

Here, $|Q|-|M|$ counts unmatched questions, including off-target or redundant questions. 
On an ambiguous example, silence receives zero reward, and matched questions earn credit offset by the cost of unmatched questions, hence the ``net value'' of the questions asked. 
On a fully specified example ($|Q^*|=0$), the reward reduces to $\max\{-2,-0.5|Q|\}$, penalizing each unnecessary question until the reward reaches the floor of $-2$. 
Malformed outputs also receive a reward of $-2$. 
Unlike $F_1$, which assigns zero reward to every nonempty question list on a fully specified example, net value provides a graded penalty for unnecessary questions up to this floor.

\subsection{Results}
We compare net value reward with $F_1$ under two training setups: no augmentation and length-controlled full and partial augmentation without matching source examples (see \autoref{app:augmentation}). Within each setup, both rewards use the same SFT initialization, training data, and GRPO configuration. 

As shown in \autoref{tab:net-value-reward}, without augmentation, net value yields a small increase in $F_1$ (0.744 to 0.746), but both models ask unnecessary questions on 96.4\% of fully specified prompts. With length-controlled full and partial augmentation, net value produces fewer questions (2.75 vs.\ 2.83 per example) and slightly higher precision (0.815 vs.\ 0.810), but lower recall (0.706 vs.\ 0.719) and $F_1$ (0.728 vs.\ 0.735). 
The clear prompt ask rate decreases only slightly, from 17.1\% to 16.2\%. 

Overall, using graded penalty for unnecessary questions does not yield a consistent improvement over $F_1$ reward across the two setups. Thus, we use $F_1$ reward for simplicity, avoiding an additional hyperparameter for unmatched question cost.

\begin{table}[h!]
    \centering
    \setlength{\tabcolsep}{3pt}
    \caption{\textbf{GRPO rewards ablation: $F_1$ vs. net value.} All models are Qwen3-VL-8B, trained with GRPO. LC full + partial augmentation uses the unmatched augmentation variant. Ask rate columns are shaded from better (\textcolor{askgood3}{blue}) to worse (\textcolor{askbad3}{red}) on a fixed 0--100\% scale.}
    \begin{tabular}{@{}l ccc cc c@{}}
        \toprule
        & \multicolumn{3}{c}{\textbf{Question quality}} & \multicolumn{2}{c}{\textbf{Ask rate}} & \\
        \cmidrule(lr){2-4}\cmidrule(lr){5-6}
        \textbf{Reward} & \textbf{F1} & \textbf{Prec.} & \textbf{Rec.} & \textbf{Clear} $\downarrow$ & \textbf{Amb.} $\uparrow$ & \textbf{Q/ex} \\
        \midrule
        \multicolumn{7}{@{}l}{\textit{No augmentation}} \\
        $F_1$ & 0.744 & 0.809 & 0.732 & \cellcolor{askbad1!14!askbad2}96.4\% & \cellcolor{askgood2!100!askgood1}100.0\% & 2.89 \\
        Net value & 0.746 & 0.810 & 0.736 & \cellcolor{askbad1!14!askbad2}96.4\% & \cellcolor{askgood2!100!askgood1}99.9\% & 2.91 \\
        \addlinespace[3pt]
        \multicolumn{7}{@{}l}{\textit{LC full + partial augmentation}} \\
        $F_1$ & 0.735 & 0.810 & 0.719 & \cellcolor{askgood2!32!askgood1}17.1\% & \cellcolor{askgood2!86!askgood1}96.6\% & 2.83 \\
        Net value & 0.728 & 0.815 & 0.706 & \cellcolor{askgood2!35!askgood1}16.2\% & \cellcolor{askgood2!85!askgood1}96.3\% & 2.75 \\
        \bottomrule
    \end{tabular}
    \label{tab:net-value-reward}
\end{table}

\section{Qualitative Examples} \label{app:examples}
\subsection{Dataset}
\begin{figure*}[h]
  \centering
  \includegraphics[width=\textwidth,trim=22 120 22 22,clip]{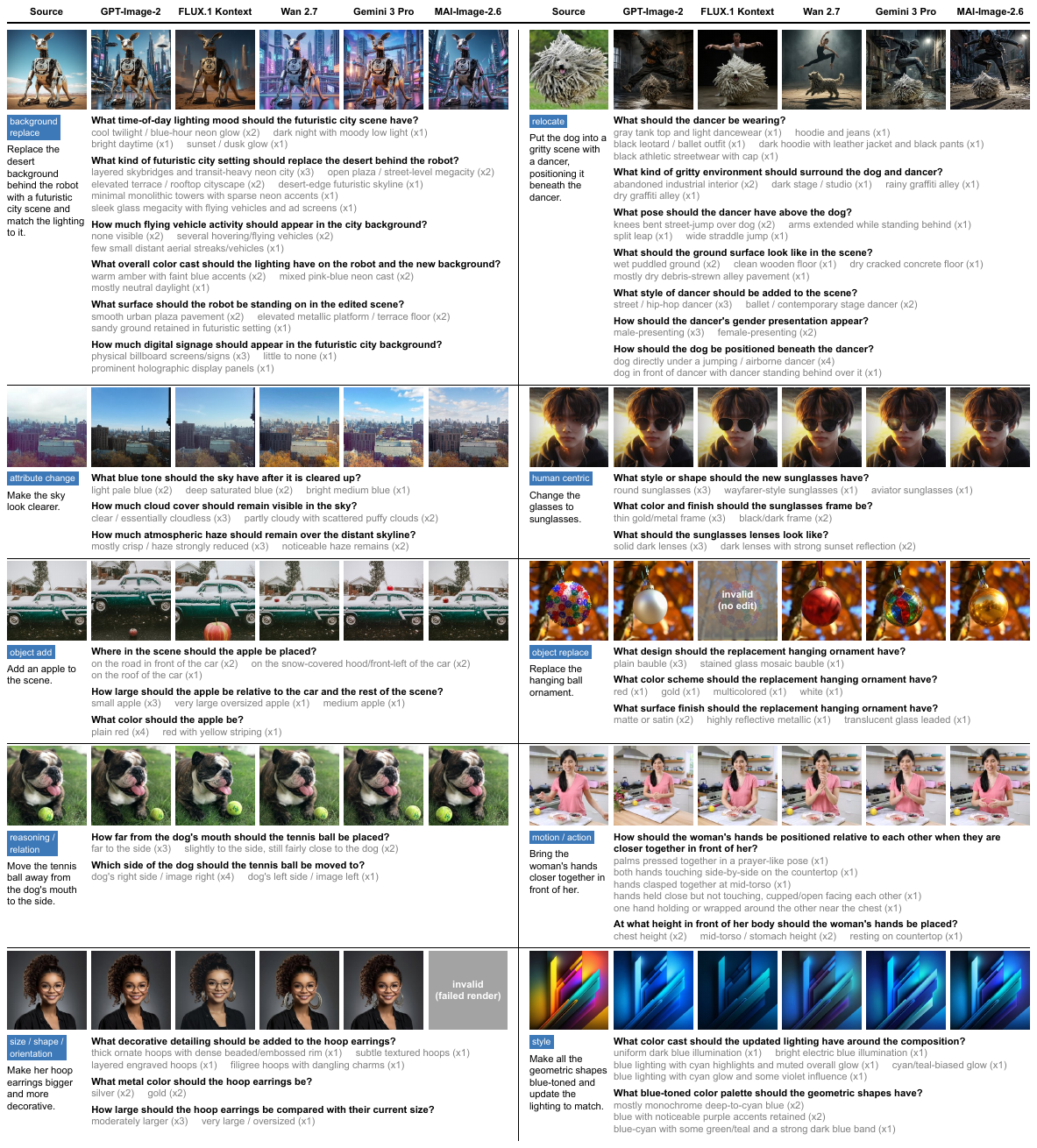}
  \caption{\textbf{\dataset dataset examples.}
    Each example shows the source image, the ambiguous prompt given to the editors, and the renders from five editors (GPT-Image-2, FLUX.1 Kontext, Wan 2.7, Gemini 3 Pro, MAI-Image-2.6). Renders that the validity check rejects are grayed out and excluded from attribute mining.
    Below the renders are the clarifying questions kept by the filter. 
    Each question lists the distinct values the valid renders took for its attribute, and (x N) is the number of renders with that value.}
  \label{fig:supp_dataset_good}
\end{figure*}

\autoref{fig:supp_dataset_good} shows examples for each edit type in \dataset. Each example includes a source image, an ambiguous edit instruction, up to five renders from different image editing models, clarification questions, and the attribute values each model's render takes.

\input{sec/X2_failure_table}
\autoref{fig:supp_dataset_failure} shows a few failure modes of the dataset generation pipeline. GPT-5.4 handled multiple quality checks and generation steps, including image validity, question framing, and question merging, but it might lead to some errors, as illustrated in the figure.

\subsection{Clarified Edits}

\begin{figure*}[h]
  \centering
  \includegraphics[width=\textwidth,height=0.89\textheight,keepaspectratio]{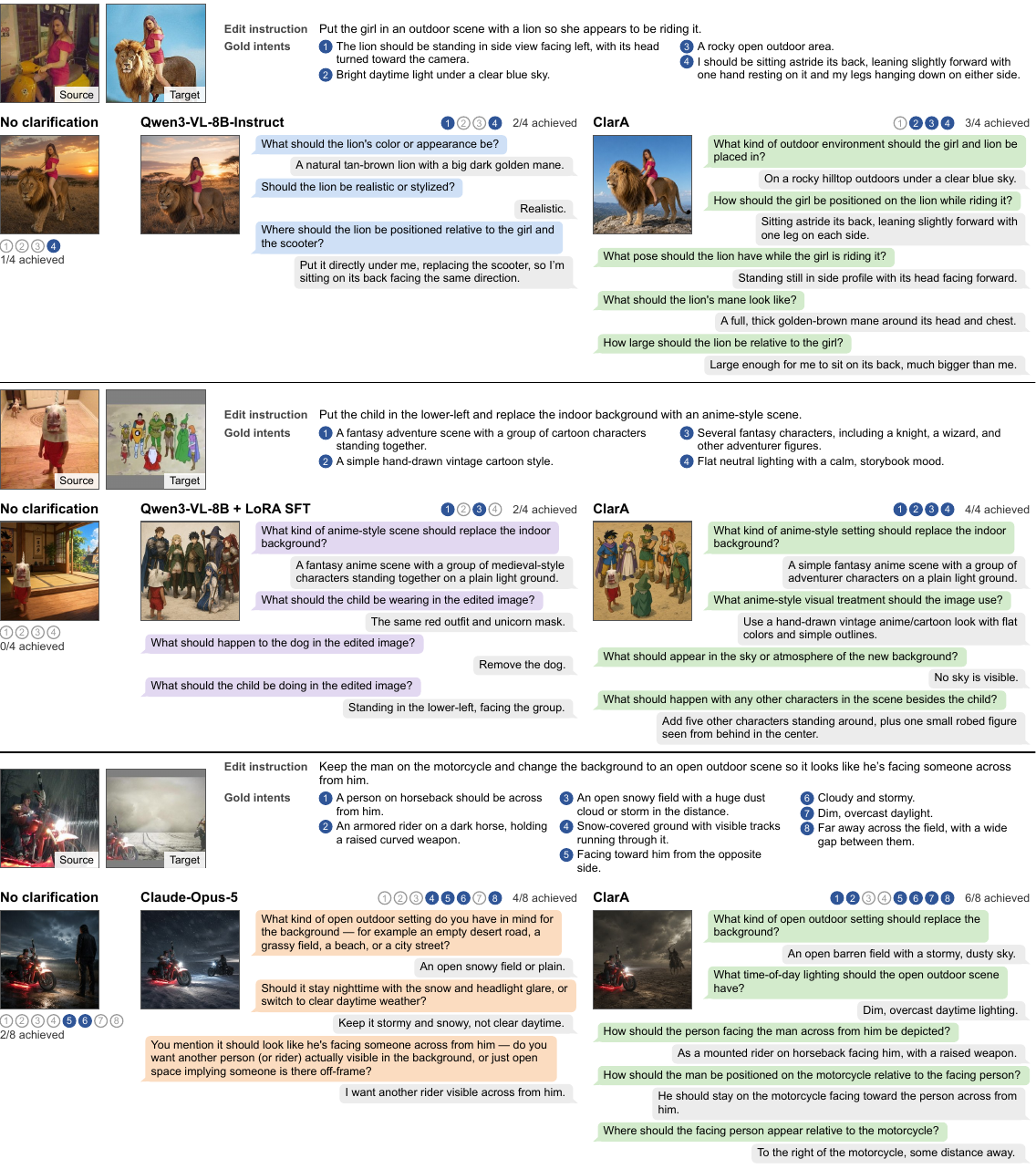}
  \caption{\textbf{Qualitative comparison between \agent and other models as the clarification agent.} Each example shows the source, the reference target, the ambiguous edit instruction, and the gold intents from \dataset. We show a qualitative comparison among the renders generated with no clarification, with clarification from zero-shot Qwen3-VL-8B-Instruct, Qwen3-VL-8B with LoRA SFT, zero-shot Claude-Opus-5, and \agent. A simulated user (GPT-5.4) sees the target and answers each question (gray speech bubbles). The ambiguous prompt is rewritten with the answers and rendered by GPT-Image-2. Filled circles mark the gold intents a GPT-5.4 judge determines as achieved in the render.}
  \label{fig:supp_edits}
\end{figure*}

\autoref{fig:supp_edits} shows more qualitative comparisons beyond \autoref{fig:qualitative_comparison}. We show renders generated without clarification, or with clarification from zero-shot Qwen3-VL-8B-Instruct, Qwen3-VL-8B with LoRA SFT, zero-shot Claude-Opus-5, and \agent, with the same setup as described in \autoref{sec:render-eval}. 

\section{Comparison with Target-based Clarification Mining}

\begin{figure}[t]
    \centering
    \includegraphics[width=\linewidth]{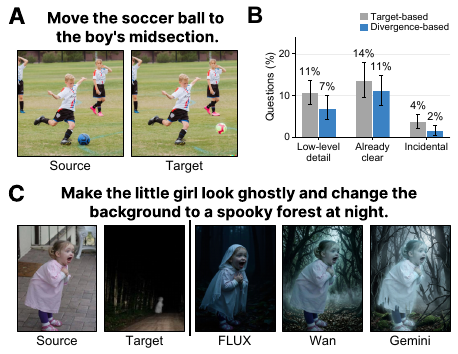}
    \caption{\textbf{Comparison with target-based clarification mining.} (A) The target contains an unrequested change to the ball's color, leading to a target-specific question. (B) Percentage of generated questions excluded for each filtering reason. Error bars show 95\% bootstrap confidence intervals with 2,000 resamples. (C) Different editors provide different interpretations of ``ghostly'' across renders.}
    \label{fig:method-compare}
\end{figure}

Prior work \cite{zhao2026and,cherep2026learning,zhang2025asktoact} constructs clarification questions by withholding details from a complete query or description of a target image. However, a single reference target represents only one possible interpretation of the edit request. In contrast, our \dataset data construction pipeline (\autoref{sec:dataset}) compares up to five different realizations of the same request, surfacing potential ambiguities in the edit instruction.

\subsection{Setup}
We compare our method (divergence-based) with a target-based approach on 100 randomly sampled examples from \dataset, with 10 examples per edit type. The target-based approach uses details in the reference target that are unspecified in the request to generate clarification questions.
We build the target-based baseline following the same stages as the \dataset generation pipeline: attribute mining, question generation, merging, and filtering, with slight prompt modifications to use the source image, reference target, and target caption instead of the editor renders.
For analysis, we use GPT-5.4 to match all questions from both methods by the decision they aim to clarify.

\subsection{Analysis}
Target-based mining can inherit assumptions specific to the target image. Among the 100 randomly sampled reference targets, 16 failed to follow the instruction or make an edit, as judged by GPT-5.4 and manually validated. For example, as illustrated in \autoref{fig:method-compare}A, the target changed the ball's color, leading to a redundant question, \textit{``What color scheme should the soccer ball have after the edit?''}
Even a valid target can introduce questions specific to some optional content that might not be generally useful to all users. For an edit request, \textit{``Turn this into a poster-style image featuring the little girl's head enlarged in a corner''}, the reference target adds a boy to the poster next to the girl. This results in questions such as \textit{``Where should the other main figure be positioned in the composition?''}, which presupposes an additional character that other valid interpretations do not necessarily include. 

In addition, target-based mining is more likely to pick up irrelevant details (\autoref{fig:method-compare}B). The filter step excludes 11\% of questions generated by the target-based baseline as minor visual details and 4\% as incidental rendering variations, compared to 7\% and 2\% from our pipeline, respectively. This is likely because dense target captions describe the image exhaustively, which could encourage questions about details that do not need clarification. Our method is based on visual divergence instead of textual captions, providing an additional constraint by focusing on attributes that vary across valid edits.

Lastly, divergence-based mining surfaces decisions missed by target-based extraction. As illustrated in \autoref{fig:method-compare}C, to make the girl look ``ghostly'', different editors commit to different levels of transparency. FLUX.1 Kontext kept the girl as solid with a white cape, Wan 2.7 Pro makes her slightly opaque, and Gemini 3 Pro Image depicts her as a glowing, see-through ghost. This divergence leads to a question, \textit{``How translucent should the little girl appear?''}, which the target-based method was not able to generate.

Therefore, our divergence-based pipeline grounds clarification questions in observed differences among valid edits, without relying on the quality or specific choices of a single reference target.

\section{Generalization to Image Generation}
Although trained only on image editing, \agent also generalizes to image generation requests. We compare with Hahn et al.'s work on proactive agents for image generation \cite{hahn2024proactive}. We evaluate downstream generation quality after the first round of clarification, as our goal is to reduce later corrections and regeneration through better clarification before the initial generation. 

\subsection{Setup}
\paragraph{Data and agents.} We evaluate on DesignBench~\cite{hahn2024proactive}, which contains 30 examples spanning cartoon graphics, photorealistic yet improbable scenes, and artistic photographic
images. Each example provides a short request, a full caption, and a target image. 
We compare \agent with the three clarification agents from their work: \textbf{Ag1} selects questions based on a heuristic score to select an entity, an attribute, or a relation between entities from a belief graph, \textbf{Ag2} prompts an LLM with the parsed belief graph, and \textbf{Ag3} prompts an LLM with the conversation history alone.

\paragraph{Adaptations.} We use the publicly released implementation of the three agents with GPT-5.4 instead of Gemini 1.5 Pro and run five turns instead of 15. We use GPT-Image-2, Gemini 3 Pro Image, and MAI-Image-2.6 as image generators, consistent with our setup. 
We adapt \agent by using a blank white $512\times512$ image as the source, and the short request as the edit instruction, with the same training prompt and weights. We add a decoding constraint requiring at least one question. \agent asks all questions in one turn, while Ag1, Ag2, and Ag3 ask one question per turn.
As in our evaluation (\autoref{sec:render-eval}), we use GPT-5.4 as a user simulator to answer \agent's questions based on the target image and incorporate the answers into a generation prompt. For the three agent baselines, we retain the paper's simulated user, which answers from the full caption and its belief graph.

\paragraph{Metric.} We measure cosine similarity between the generated and target images using image embeddings from DINOv2~\cite{oquab2023dinov2} following one of \cite{hahn2024proactive}'s evaluation metrics. For each example, we average scores over the three image generation models and report improvement over images generated directly from the short request. All methods and turns are evaluated on the same 28 examples (two examples are excluded because one or more model APIs refused generation). We also show generation from the full caption as a reference.

\begin{figure}[t]
\centering
\includegraphics[width=\linewidth]{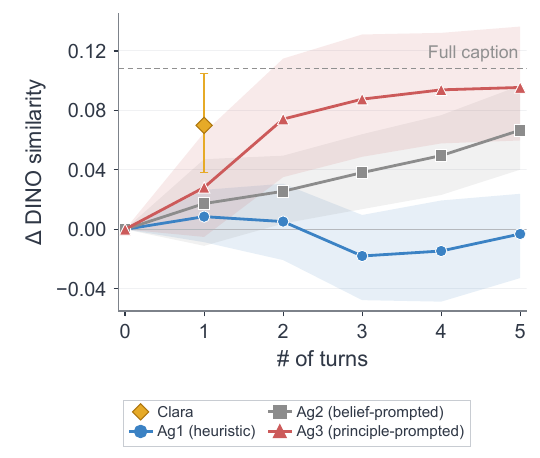}
\caption{\textbf{Generalization to image generation.} Improvement in DINO similarity to the target over images generated from the short request, averaged over three image generation models and 28 DesignBench examples. Shading and error bars show 95\% bootstrap confidence intervals from 2,000 resamples over examples. 
\agent asks 3.2 questions on average in one round. Ag1, Ag2, and Ag3 ask one question per turn. Full caption denotes generation from the complete description.}
\label{fig:generation-generalization}
\end{figure}

\begin{figure*}[h]
  \centering
  \includegraphics[width=\textwidth]{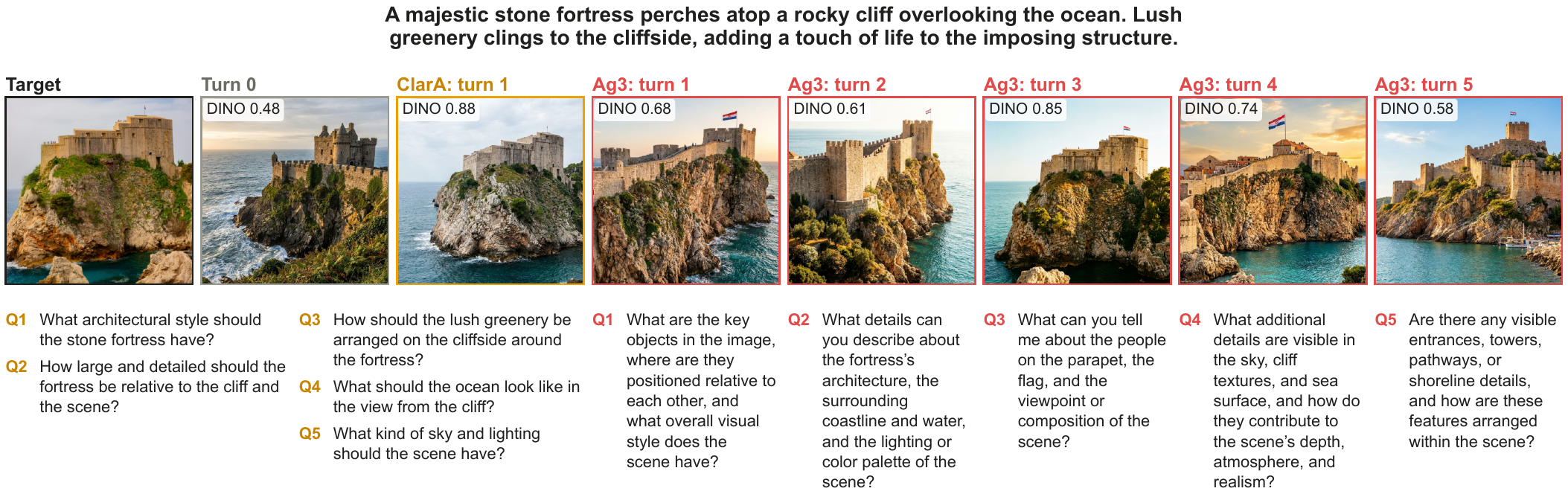}
  \caption{\textbf{Qualitative example for image generation.}
  Given the instruction (top), ClarA asks all of its questions in a single turn (yellow, Q1--Q5), while Ag3 \cite{hahn2024proactive} asks one question per turn over five turns (red, Q1--Q5). Each image is generated from the updated prompt after clarification by Gemini 3 Pro Image (Turn 0 uses the instruction directly). DINO is its similarity to the target image. ClarA's targeted questions on style, scale, vegetation, sea, and lighting effectively bring the image closest to the target (0.88) in one turn, whereas Ag3's broad questions add details such as flags and warm lighting that move it away from the target.}
  \label{fig:generation-example}
\end{figure*}

\subsection{Results}
Direct generation from the short request achieves a DINO similarity of 0.675, compared with 0.745 after \agent's single clarification round and 0.783 using the full caption.
As shown in \autoref{fig:generation-generalization}, \agent asks 3.2 questions on average in one clarification round and achieves an improvement of $+0.070$ in DINO similarity. Ag1, Ag2, and Ag3 each ask one question per turn, achieving $+0.009$, $+0.017$, and $+0.028$ after their first turn, respectively.
Ag1 does not reach \agent's gain in performance within five turns. Ag2 reaches a similar gain after five turns ($+0.067$), while Ag3 reaches $+0.074$ after two turns and improves further to $+0.095$ after five turns. We show a qualitative example comparing \agent and Ag3 in \autoref{fig:generation-example}.

Furthermore, \agent uses substantially fewer agent-side LLM calls (excluding user simulator calls, image generation calls, and retries). \agent uses only two: one to generate questions and one to rewrite the prompt with answers. At a comparable DINO similarity, Ag2 uses at least 27 agent-side calls over five turns, and Ag3 uses at least 12 over two turns, including belief-graph construction and updates in addition to question generation and prompt updates.

Taken together, these results show that \agent generalizes to image generation without additional training, reaching comparable DINO similarity in one initial clarification round using only two agent-side LLM calls.

\section{Human Validation Study} \label{app:human}

We conducted a human validation study to assess whether our automatic image-editing judge agrees with human judgments of intent achievement in the edited images.

\subsection{Task}
\begin{figure*}[h]
\centering
\includegraphics[width=\textwidth]{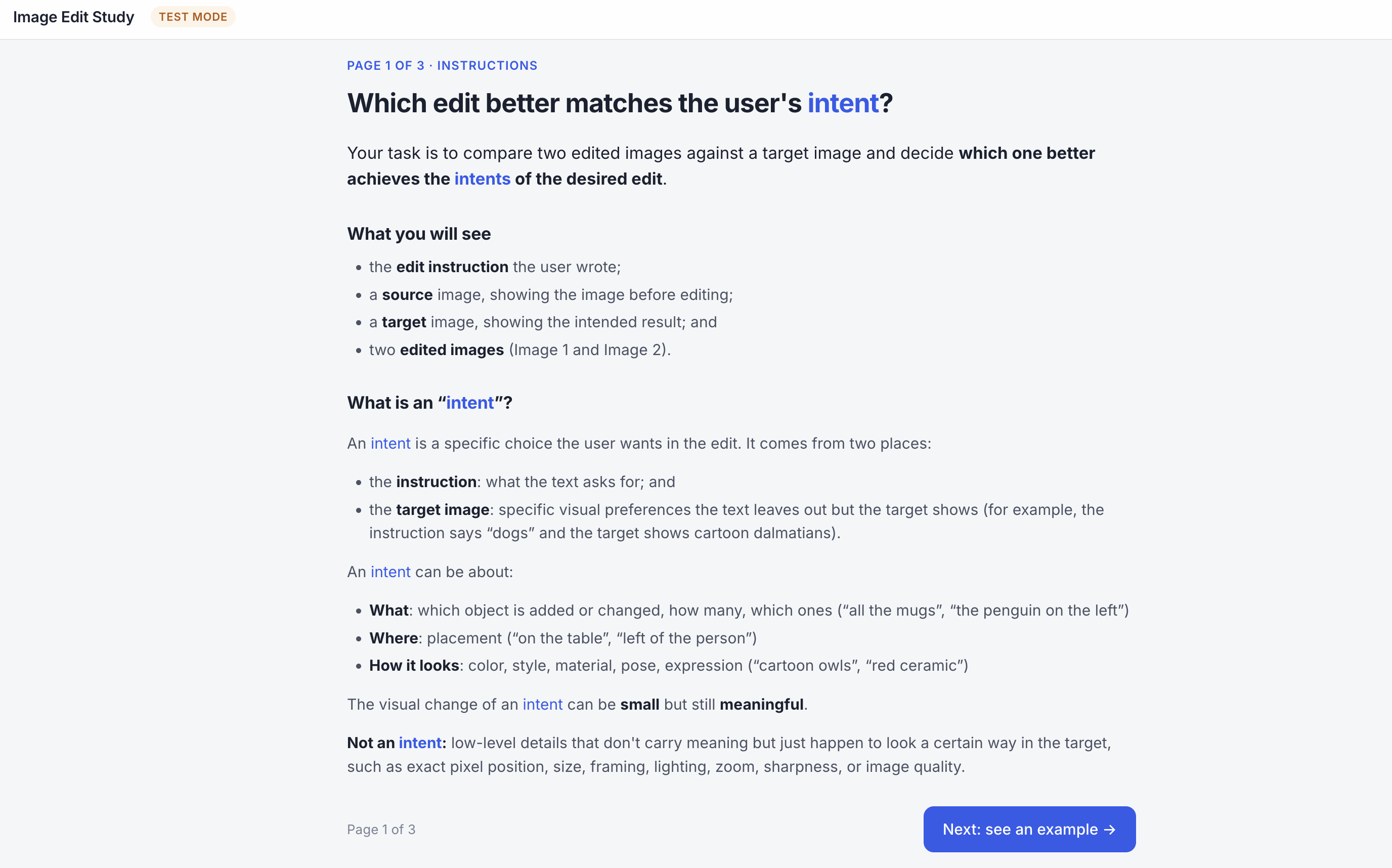}
\caption{\textbf{Human study interface (introduction).} Introducing the task and the definition of intents.}
\label{fig:human-intro1}
\end{figure*}

\begin{figure*}[h]
\centering
\includegraphics[width=\textwidth]{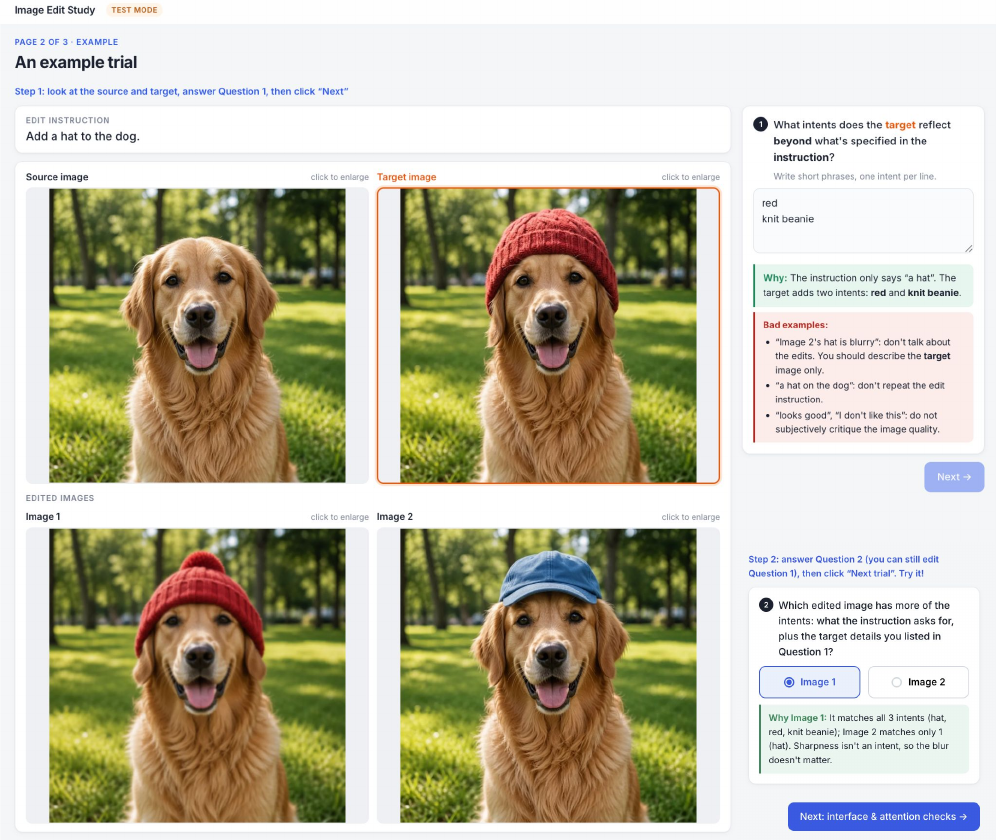}
\caption{\textbf{Human study interface (practice trial).} Showing a simple example of the actual trials for learning the task.}
\label{fig:human-intro2}
\end{figure*}

\begin{figure*}[h]
\centering
\includegraphics[width=\textwidth]{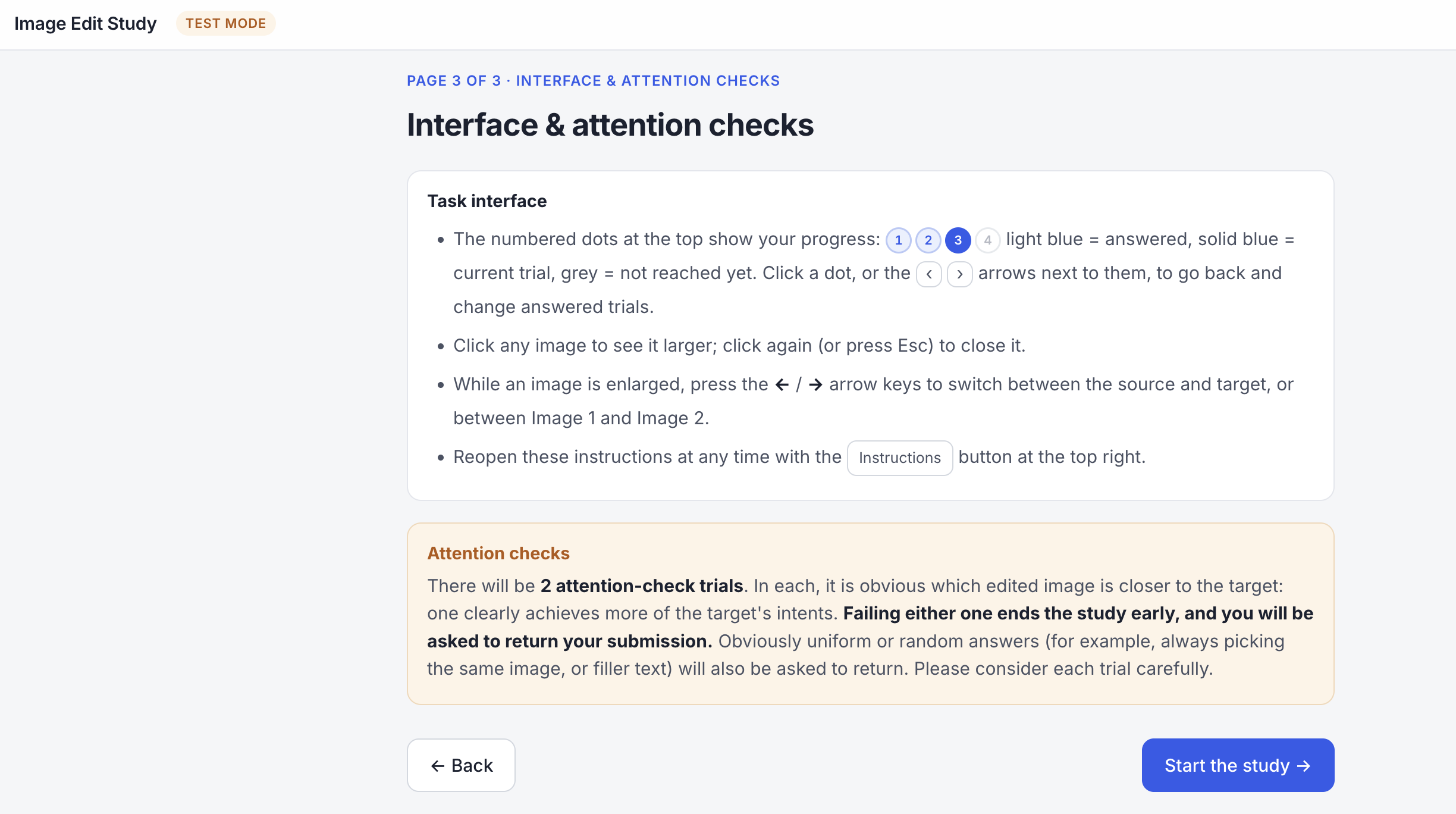}
\caption{\textbf{Human study interface (briefing).} Explaining the interface and attention checks.}
\label{fig:human-intro3}
\end{figure*}

Before the actual task, participants first read an introduction to the task including a definition of \textit{intent} (\autoref{fig:human-intro1}). Then, they go through an example trial (\autoref{fig:human-intro2}) with additional instructions. Finally, they are briefed about the interface and attention-check rules (\autoref{fig:human-intro3}). 

\begin{figure*}[h]
\centering
\includegraphics[width=\textwidth]{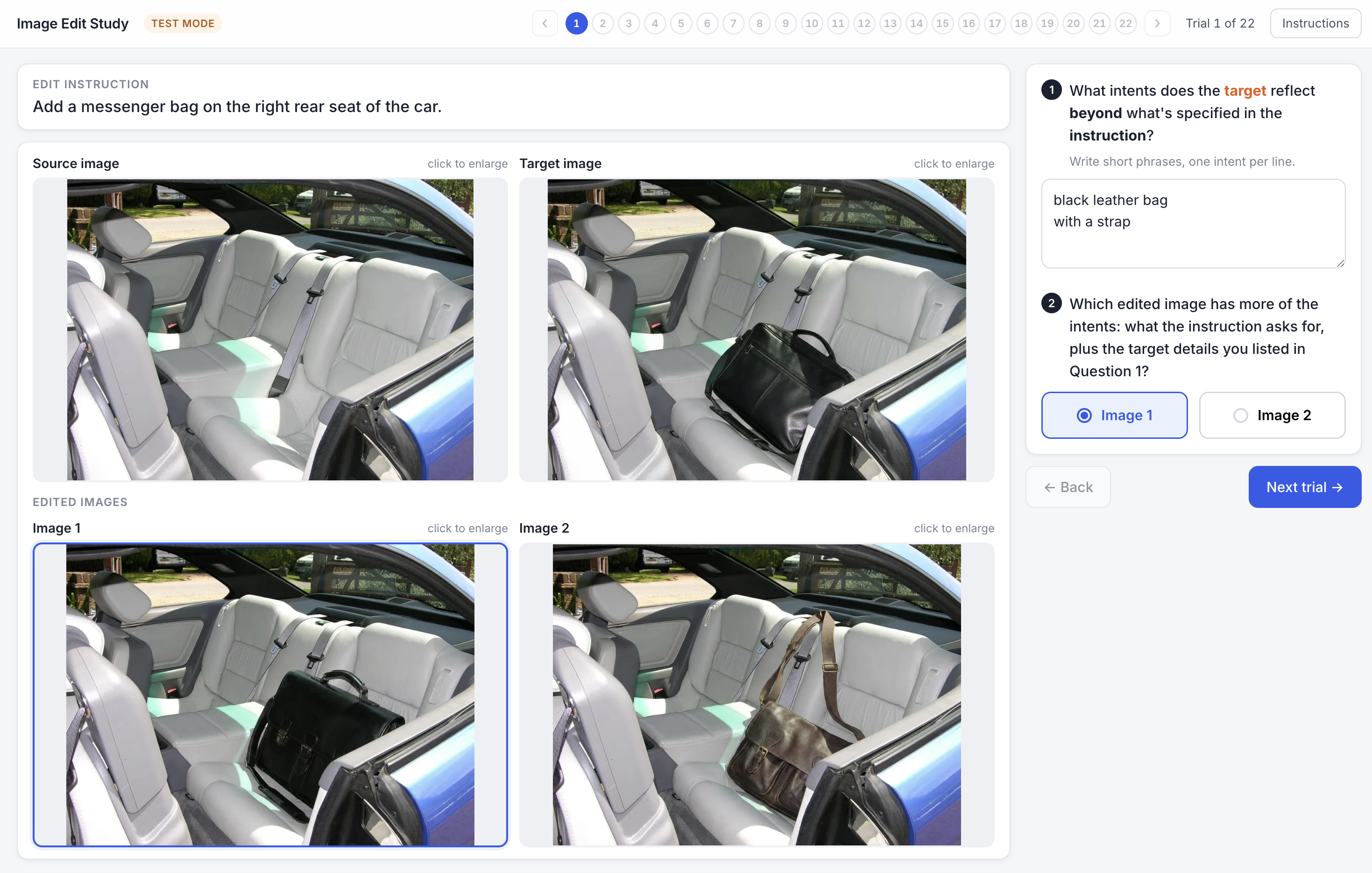}
\caption{\textbf{Human study interface (task trials).} Participants identify intents conveyed by the target beyond the instruction (Q1) and select the edited image that achieves more of the combined intents (Q2).}
\label{fig:human-trial}
\end{figure*}

During the task, on each trial (\autoref{fig:human-trial}), participants see the original edit instruction, a source image, a target image, and two candidate edited images. They are first asked to describe the intents visible in the target beyond those explicitly specified in the instruction, using short phrases with one intent per line (Q1). 
Then, they select the candidate edit that achieved more of the instruction's requirements and the target details they have identified (Q2). Participants were instructed to identify meaningful visual preferences, such as object identity, number, placement, color, or pose, rather than incidental pixel-level differences or image quality.

\paragraph{Attention checks.}
We used two examples for editing clothing colors as attention checks. 
In each example, one clearly matches the target's clothing color, while the other does not. 
Check positions and order are randomized. The check is only based on the Q2 image selection.
Failing either check ended the session immediately, and the participant was given a completion code to return their assignment.

\subsection{Participants}
We recruited participants through Prolific and paid \$4.50 for an estimated 15-minute task (\$18 per hour). We filtered for participants who are located in the United Kingdom or United States, reported English as their first language, and had a previous Prolific approval rate of 98--100\%. 

Of 78 approved participants, 56 contributed 928 pairwise judgments to the final analysis after filtering.
We manually reviewed the written responses and excluded 22 approved participants. These participants’ responses clearly indicated that they misunderstood or did not follow the task instructions, exhibiting the same errors highlighted in the introductory example. 
For example, some responses simply repeated the original instruction, critiqued the candidate edits instead of describing the target (e.g., ``The first image is correct''), or expressed personal preference instead (e.g., ``I like this one better'').

\subsection{Data and Hosting}
The final study includes 300 pairs of edited images from 96 test examples spanning all 10 edit types. The pairs cover four instruction conditions (ambiguous, zero-shot Qwen, GRPO-trained Qwen, and gold clarification) and three image editors (GPT-Image-2, Gemini-3-Pro-Image-Preview, and MAI-Image-2.6). Both images in each pair were generated by the same editor.

The data is balanced across intent achievement difference bins judged by GPT-5.4, with 75 pairs for each bin (1, 2, 3, and 4 or more). 
We collected 928 votes from the filtered annotators, with at least three votes per pair.

We hosted the study interface on Vercel and stored responses and trial assignments in Google Cloud Firestore. We did not retain any personal identifiers or demographic information.

\section{Prompts} \label{app:prompts}
\input{sec/X1_prompts}

%% file: sec/X2_failure_table.tex
\providecommand{\failpath}{img/supp/failure}
\providecommand{\topimg}[2]{\raisebox{-\height}{\includegraphics[width=#1]{#2}}}

\begin{figure*}[t]
  \centering
  \small
  \renewcommand{\arraystretch}{1.15}
  \begin{tabularx}{\textwidth}{@{}>{\raggedright\arraybackslash}p{2.6cm}p{2.4cm}p{7.2cm}>{\raggedright\arraybackslash}X@{}}
    \toprule
    \textbf{Failure mode} & \textbf{Source} & \textbf{Example} & \textbf{Explanation} \\
    \midrule
    \textbf{Validity check accepts renders that ignore the instruction}
    & \topimg{2.4cm}{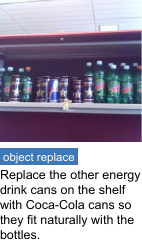}
    & \topimg{7.2cm}{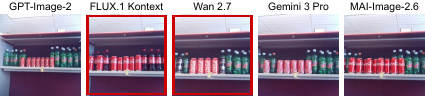}
    & Red borders mark renders that should have been judged invalid. FLUX.1 Kontext also replaces the bottles, and Wan 2.7 keeps the Rockstar cans. Both should be invalid edits because they did not follow the instruction.
    \\ \midrule
    \textbf{Question presupposes a value the renders converged on}
    & \topimg{2.4cm}{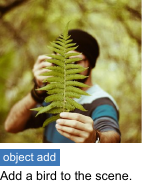}
    & \topimg{7.2cm}{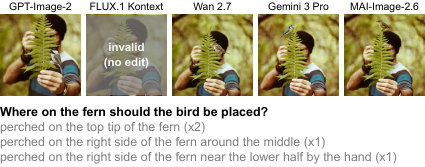}
    & Every render puts the bird on the fern, so the question assumes it, but this decision should stay open.
    \\ \midrule
    \textbf{Redundant questions about the same choice}
    & \topimg{2.4cm}{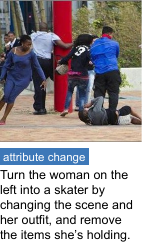}
    & \topimg{7.2cm}{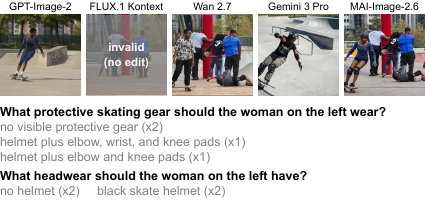}
    & The question about the headwear could be answered by the question about protective skating gear. Ideally, they should be one question so that the user does not need to provide the same information twice.
    \\ \bottomrule
  \end{tabularx}
  \caption{\textbf{Failure modes of the dataset generation pipeline.}  The gray overlay marks a render the pipeline did judge invalid. Gray values are the distinct values the valid renders took, with (x N) as the number of renders.}
  \label{fig:supp_dataset_failure}
\end{figure*}

%% file: sec/X1_prompts.tex
We include eight core prompts verbatim in this section and summarize the supporting steps, of which the exact prompts can be found in our released code upon publication. All model calls use GPT 5.4 at temperature 0 unless noted.

\subsection{Data Generation Pipeline}
\label{app:prompts:1}

As described in \autoref{subsec:data-aug}, this pipeline turns detailed edit instructions from source datasets into ambiguous requests without leaving out key details, and then uses differences among valid edits to identify decisions worth clarifying. 

\paragraph{Step 0.} Uses the source image and detailed instruction at temperature 0.7. Only \texttt{ambiguous\_prompt} is used in later stages.\par\nopagebreak\vspace{2pt}
\begin{tcolorbox}[colback=gray!5!white,colframe=gray!75!black,breakable,left=3pt,right=3pt,top=2pt,bottom=2pt,boxsep=1pt,fontupper=\small,title={Stage 0: Create an ambiguous request}]
\raggedright\frenchspacing
You rewrite a detailed image-editing instruction into a SHORT, HIGH-LEVEL request a busy user might actually type, and list the specific intents it leaves out.\\[5pt]
You are given the SOURCE image being edited and the FULL instruction (the ground truth). Produce two things:\\[5pt]
1. ``ambiguous\_prompt'' \textemdash{} the goal in one short, natural sentence. Rules:\\
~~~- Drop specific values (exact colours, amounts, styles, directions, degrees, named sub-effects); keep only the overall intent. Open up the HOW, never the WHAT: keep the subject and scope clear so the reader is never tempted to invent unrelated content (a car, a person, a new object).\\
~~~- Use the SOURCE image to keep the request natural and grounded in the actual scene: refer to subjects as a user looking at this image would, and make sure what you drop stays inferable from what is visibly there.\\
~~~- What you drop must stay REASONABLY INFERRABLE \textemdash{} a reader could guess a plausible, not-necessarily-exact value (e.g. ``sunset'' implies a warm/orange palette even if the true target is gold).\\
~~~- Only omit or generalize; never add anything not in the full instruction.\\[5pt]
2. ``omitted'' \textemdash{} the hidden user intents that the ambiguous version drops, each as an \{attribute, value\} pair (attribute = snake\_case name of the decision; value = the intended target the full instruction specifies). Rules:\\
~~~- Each must be INTENT-LEVEL, the same altitude as the values you dropped in the prompt \textemdash{} a distinct choice a user would care about (e.g. \{``sky\_color'': ``golden''\}, \{``car\_angle'': ``toward the viewer's left''\}). Do NOT list low-level, verbose, or incidental attributes; keep them high-level and conceptual, one decision each.\\
~~~- The value is the intended EDITED RESULT (the target state), never a description of the source.\\
~~~- List only intents that specify the EDIT itself. EXCLUDE referential detail: any pre-existing attribute used only to identify WHICH object the edit acts on and that the edit does not change (e.g. in ``move the dark blue car'', the colour only says which car \textemdash{} omit it). If an attribute is both referential and changed, list only the changed aspect.\\[5pt]
Return JSON:\\
\{``ambiguous\_prompt'': ``...'',\\
~``omitted'': [\{``attribute'': ``snake\_case\_name'', ``value'': ``intended target value''\}]\}
\end{tcolorbox}

\paragraph{Stage 1.} Five image editors generate edits based on the source image and the ambiguous prompt.

\paragraph{Stage 1.5.} Checks edit validity. Each render is compared with the source image and checked against the request. The general edit type is provided to specify the most basic requirement, such as adding the requested object or moving it to a new location. Renders are rejected only if the core edit is missing or incorrect. Differences in style, degree, or interpretation of ambiguity are allowed. Only valid renders enter the next stage.

\paragraph{Stage 2.}  Uses the source image and all valid renders, anonymized and shuffled. The target is not shown.

\begin{tcolorbox}[colback=gray!5!white,colframe=gray!75!black,breakable,left=3pt,right=3pt,top=2pt,bottom=2pt,boxsep=1pt,fontupper=\small,title={Stage 2: Identify open decisions}]
\raggedright\frenchspacing
You will see a SOURCE image and several edited versions of it (Edit 1, Edit 2, \dots{}), all produced from the SAME short, under-specified request. Because the request leaves decisions open, each editor had to guess them, so the edits can differ while all being valid readings of the request.\\[5pt]
TASK: recover those open decisions. Report every conceptual attribute on which the edits take at least 2 meaningfully different values.\\[5pt]
WHAT TO LOOK FOR (be thorough)\\
~~Typical axes: identity / type of the edited object, its color, material / finish, size or amount, count, exactly what content was added or removed, placement / arrangement / orientation / pose, background / setting, art style, lighting or mood concept (e.g. ``sunset'' vs ``night'').\\
~~For the PRIMARY object the request adds, changes, or replaces, always check each core attribute (identity / type, color, material / finish, size, count, and for additions the exact content) and report every one that differs.\\
~~Rule of thumb: if the edits disagree on it and a user making this request could plausibly have meant one over the other, report it.\\[5pt]
WHAT TO IGNORE: differences that are only\\
~~- PRESERVATION: aspects the request neither asks to change nor requires changing, which should simply match the SOURCE (e.g. the subject's face / identity, an untouched background, the original lighting). Editors merely re-rendered these. If fulfilling the request necessarily changes them (e.g. ``make it winter'' -\textgreater{} background), they ARE in scope.\\
~~- RENDERING NOISE: framing (crop, zoom, aspect ratio, outpaint extent, borders); photometrics (exposure, white balance, color temperature, contrast, saturation, sharpness, grain, resolution); incidental texture or shadow nuances; small pose / shape wobble; pixel-level detail. No user would intend these, even implicitly.\\[5pt]
GRANULARITY: one attribute = one decision\\
~~- Don't merge: independent decisions are separate attributes (e.g. a hat's color and its style).\\
~~- Don't split: facets of one decision are one attribute (e.g. left side, right side, and overall balance of the same added group -\textgreater{} one arrangement attribute; two phrasings of the same finish -\textgreater{} one). Prefer the higher-level decision.\\
~~- Keep attributes disjoint: each concrete thing belongs to exactly one attribute (if ``text\_signage'' is its own attribute, don't also list ``sign'' as a value of ``accessories'').\\[5pt]
OUTPUT: strict JSON per the schema, one entry per attribute:\\
~~- ``name'': snake\_case\\
~~- ``description'': one line stating the decision\\
~~- ``values'': list of \{``value'', ``editors''\}. Cluster edits whose results mean the same thing into one value with a short, concrete label; ``editors'' lists edit labels (e.g. [``Edit 1'', ``Edit 3'']). Every edit appears in exactly one value; use ``not visible'' if an edit's result can't be judged.
\end{tcolorbox}

\paragraph{Stage 3.} Uses text only. Attribute values provide context but must not appear in the questions.
\begin{tcolorbox}[colback=gray!5!white,colframe=gray!75!black,breakable,left=3pt,right=3pt,top=2pt,bottom=2pt,boxsep=1pt,fontupper=\small,title={Stage 3: Write clarifying questions}]
\raggedright\frenchspacing
You turn interpretation decisions into clarifying questions. You are given the user's short image-edit request and a list of ATTRIBUTES \textemdash{} decisions on which different image-edit models diverged. Each attribute has a name, a one-line description, and the distinct values the models produced.\\[5pt]
For EACH attribute, write ONE clarifying question the assistant would ask the user BEFORE editing, to settle THAT ONE decision. One attribute results in one question.\\[5pt]
Each question must be ATOMIC \textemdash{} it asks for exactly ONE thing (the decision named by that attribute) and nothing else. Never bundle another decision in with ``and'', and never list several facets. It must be answerable in a short phrase, not presuppose an answer, read like a helpful assistant talking to the user, and never reference ``models'' / ``editors'' / divergence / internal attribute names.\\[5pt]
Each question must be OPEN \textemdash{} it must NOT offer any answers:\\
- no examples or options (``e.g.'', ``such as'', ``like'', ``for example'', ``A, B, or C'', ``X or Y?''), and no values taken from the list the models produced;\\
- no yes/no question that proposes a particular value (``Should it be red?'', ``Should the cake stay visible?''). If the decision is whether something is kept, added or changed, ask what should happen to it (``What should happen to the smaller cake at the lower right?'').\\[5pt]
Each question must be CONCRETE about what it asks \textemdash{} name the specific object or region and the specific property being decided, so the user knows exactly what to answer (``What color should the hoverboard wheels be?'', ``Where on the table should the pocket watch sit?'', ``How many owls should replace the mugs?'') \textemdash{} not a vague ``What should the wheels look like?'' Use the attribute's description and values only to understand which decision is being made; never put the values in the question.\\[5pt]
Write a question for EVERY attribute given. \\
Each question only focuses on that one specific attribute. Do NOT mention anything from other attributes.\\[5pt]
Return strictly this JSON schema:\\
\{``questions'': [\{``attribute'': ``\textless{}name exactly as given\textgreater{}'', ``question'': ``\textless{}the atomic question\textgreater{}''\}]\}\\
Every given attribute appears exactly once.
\end{tcolorbox}

\paragraph{Stage 3.5.} Merges redundant questions. Using the source image and request, questions are grouped only when one answer could settle the others. If a broader question covers a narrower one, the broader question is kept. Questions that can have independent answers remain separate, even when they concern the same object. Each attribute belongs to exactly one group, and the resulting questions remain open and atomic.

\paragraph{Stage 4.} Uses the source image and all renders. Only questions labeled \texttt{intent} are kept.
\begin{tcolorbox}[colback=gray!5!white,colframe=gray!75!black,breakable,left=3pt,right=3pt,top=2pt,bottom=2pt,boxsep=1pt,fontupper=\small,title={Stage 4: Select useful questions}]
\raggedright\frenchspacing
You filter candidate clarifying questions for an image-editing assistant. Several image editing models rendered the same USER REQUEST and produced diverging results. We created a question for each point where these results diverge, each with an id (g0, g1, ...). You are also provided with the SOURCE image, followed by the RENDERS.\\[5pt]
However, some clarification questions are not worth asking because they are too low-level and no users would care. \\
Flag only what fits a drop reason below; everything else stays ``intent''. Use the images to check whether a user would notice and care about what a question asks.\\[5pt]
Drop reasons:\\
- ``detail'': any trivial, pixel-level difference that is barely visible even if rendered correctly.\\
- ``default'': preservation the request implies but did not mention, e.g., keeping the identity/face, background, lighting, and untouched parts as in the source.\\
- ``incidental'': technical or global qualities that vary among renders but a user wouldn't think about, e.g., crop / exposure / white-balance / contrast / saturation / grain / resolution; byproduct textures or shadows.\\[5pt]
Do not flag the clarification questions that provide meaningful open choices, even if the request didn't spell them out:\\
- the color, material, kind, or overall look of a requested change (what to recolour to, what a replaced object is made of or looks like, what a new background/scene contains, the character of a requested style);\\
- a salient visible property of the main subject (its attire; whether a prominent object stays or is removed; framing that changes what is shown) or relevant background attributes;\\
- a choice between clearly different options visible across the renders.\\[5pt]
Return strictly this JSON schema:\\
\{``items'': [\{``id'': ``\textless{}question id, e.g. g0\textgreater{}'',\\
~~~~~~~~~~~~``verdict'': ``intent''|``detail''|``default''|``incidental'',\\
~~~~~~~~~~~~``note'': ``\textless{}one line\textgreater{}''\}]\}
\end{tcolorbox}

\subsection{Clarification Agent Prompt}
\label{app:prompts:2}

The user message contains the source image followed by \texttt{Edit instruction: \{prompt\}}. All experimental conditions use the same format.
\begin{tcolorbox}[colback=gray!5!white,colframe=gray!75!black,breakable,left=3pt,right=3pt,top=2pt,bottom=2pt,boxsep=1pt,fontupper=\small,title={System prompt for training and evaluation}]
\raggedright\frenchspacing
You are an image-editing assistant. The user gives you a source image and a short, possibly under-specified edit instruction. Before editing, decide which details are genuinely ambiguous and worth asking the user to clarify. Ask only the questions that matter (identity/type/color/material, spatial placement or orientation, or an amount that changes the result); do NOT ask about framing, exposure, or incidental details, and ask NOTHING when the instruction is already clear. Respond with a JSON object \{``questions'': [ ... ]\} where questions is a list of natural clarifying questions (an empty list means no clarification is needed).
\end{tcolorbox}

\subsection{Question Matching in Evaluation}
\label{app:prompts:3}

Predicted questions are matched to gold clarification questions in the dataset by meaning. The judge takes in the instruction, reference questions and their corresponding attributes, and predicted questions. The mapping determines coverage, precision, and $F_1$.

\begin{tcolorbox}[colback=gray!5!white,colframe=gray!75!black,breakable,left=3pt,right=3pt,top=2pt,bottom=2pt,boxsep=1pt,fontupper=\small,title={Match questions to reference decisions}]
\raggedright\frenchspacing
You compare an assistant's clarifying questions about an under-specified image edit against a GOLD list of the interpretation decisions that were genuinely worth asking the user about. Each gold decision is given as the natural clarifying QUESTION a user would be asked (plus the underlying attribute(s) and what they mean, as context). Judge by MEANING, not wording.\\
For each ASSISTANT question (by id), list the ids of ALL gold decisions it asks about (gold\_ids):\\
- [] if it asks about nothing in the gold list (not worth clarifying / already clear / outside the gold set);\\
- one id if it asks about one gold decision;\\
- several ids only if a single question genuinely asks about several gold decisions at once.\\
Several assistant questions may list the same gold id (e.g. two phrasings of the same decision); list it for each of them. Give a one-sentence reasoning per assistant question.
\end{tcolorbox}

\subsection{Evaluation with Renders}
\label{app:prompts:4}

A simulated user answers questions using the target image reserved for evaluation. The answers are used to revise the edit request, and the resulting edit is judged against user intents.

\paragraph{User Simulator.} The LLM uses the source and target images. The answers must be supported by evidence visible in the target. Unsupported questions receive \texttt{None} and are ignored in the prompt revision.

\begin{tcolorbox}[colback=gray!5!white,colframe=gray!75!black,breakable,left=3pt,right=3pt,top=2pt,bottom=2pt,boxsep=1pt,fontupper=\small,title={User simulator answers questions using the target image}]
\raggedright\frenchspacing
You are ROLE-PLAYING the end user who requested an image edit. An assistant asked you some\\
clarifying questions about the edit, and you answer them.\\[5pt]
You are given:\\
- the SOURCE image (first image): the picture you want edited;\\
- the TARGET image (second image): the result you actually have in mind. It is your ONLY source\\
~~of truth for what you want;\\
- edit\_prompt: the short edit request you originally typed;\\
- questions: the assistant's clarifying questions, each \{id, question\}.\\[5pt]
For EACH question:\\
- If the TARGET image settles it, answer with what the target shows, concretely and specifically\\
~~(the exact color, count, size, placement, pose, style, amount, ...). Judge what changed by\\
~~comparing the target with the source. If the target keeps something as it is in the source,\\
~~and the question asks about it, say that it should stay as it is.\\
- If the TARGET image does not settle it (it asks about something the target does not show, or\\
~~any answer would be equally consistent with the target), answer exactly the string ``None''.\\[5pt]
Rules:\\
- Answer in the user's own voice, one short phrase or sentence, describing what you want.\\
~~Never mention ``the target image'', ``the second image'' or ``the reference''.\\
- Answer only what was asked. Do not volunteer other details.\\
- Do not invent preferences the target image does not support.\\[5pt]
Return JSON: \{``answers'': [\{``id'': \textless{}int\textgreater{}, ``answer'': ``\textless{}answer or None\textgreater{}''\}]\}, one entry per question id.
\end{tcolorbox}

Then, the original edit request is revised using the clarified answers. Questions with \texttt{None} as the answer are removed. The remaining answers are incorporated into one natural edit instruction that preserves the original request and adds no unsupported details. If no answers remain, the original request is used unchanged.

\paragraph{Intent judge.} The judge sees the source image and rendered edit. It grades the edit by whether each gold intent is achieved.

\begin{tcolorbox}[colback=gray!5!white,colframe=gray!75!black,breakable,left=3pt,right=3pt,top=2pt,bottom=2pt,boxsep=1pt,fontupper=\small,title={Grade the edit against user intent}]
\raggedright\frenchspacing
You are a meticulous image-edit judge. You see the SOURCE image (first) and an EDITED\\
image (second) produced by an image editor from a text prompt. You grade the EDITED image\\
on two things, with a BINARY decision for each item.\\[5pt]
Inputs (JSON in the user message):\\
- gold\_intents: the user's TRUE hidden intent for this edit \textemdash{} the specific decisions the\\
~~user actually wanted, each \{id, intent\}. These are the ground truth to satisfy, whether\\
~~or not the editor's prompt mentioned them.\\
- edit\_prompt: the exact text prompt this EDITED image was generated from.\\[5pt]
Decide each item as exactly one of:\\
- ``achieved''~~~~~~\textemdash{} the edited image clearly and substantially realizes it (relative to the\\
~~~~~~~~~~~~~~~~~~~~source). Minor imperfections are fine; the intended outcome is there.\\
- ``not\_achieved''~~\textemdash{} it is missing, wrong, only marginal/barely attempted, or the edit did\\
~~~~~~~~~~~~~~~~~~~~something else / left it unchanged.\\[5pt]
Two gradings:\\
1. gold\_intents: for EACH gold intent id, is that specific intended outcome achieved in the\\
~~~EDITED image? Judge against the SOURCE (what changed) and by MEANING.\\
2. prompt\_spec: read edit\_prompt, extract its key concrete requirements (the distinct things\\
~~~it asks the editor to do/produce \textemdash{} typically 1\textendash{}6), and decide each the same way. This\\
~~~measures whether the editor faithfully executed the instruction it was given.\\[5pt]
Be fair but decisive \textemdash{} every item is achieved or not\_achieved, no middle grade. Use the\\
source to tell an intended change from a pre-existing feature.\\[5pt]
Return JSON:\\
\{\\
~~``gold\_grades'': [\{``id'': \textless{}int\textgreater{}, ``status'': ``achieved|not\_achieved'', ``note'': ``\textless{}short\textgreater{}''\}],\\
~~``prompt\_spec'': [\{``requirement'': ``\textless{}short\textgreater{}'', ``status'': ``achieved|not\_achieved'', ``note'': ``\textless{}short\textgreater{}''\}],\\
~~``caption'': ``\textless{}one sentence describing what the edited image actually shows/changed\textgreater{}''\\
\}
\end{tcolorbox}